\documentclass[10pt,logo,copyright]{engineai-report}
\usepackage{iftex}
\ifPDFTeX
    \usepackage[utf8]{inputenc} %
    \usepackage[T1]{fontenc}    %
\fi

\usepackage{parskip}        %
\usepackage{url}            %
\usepackage{booktabs}       %
\usepackage{amsfonts}       %
\usepackage{nicefrac}       %
\usepackage{microtype}      %
\usepackage[dvipsnames]{xcolor} %
\usepackage{graphicx}
\usepackage{animate}        %
\usepackage{subcaption}
\usepackage{tabularx}
\usepackage{makecell}
\usepackage{adjustbox}
\usepackage{setspace}
\usepackage{todonotes}
\usepackage{colortbl}
\usepackage{wrapfig}

\definecolor{rankbest}{RGB}{144,238,144}
\definecolor{rankmid}{RGB}{255,255,180}
\definecolor{rankworst}{RGB}{248,150,150}
\definecolor{deltadarkpos}{RGB}{50,180,50}
\definecolor{deltalightpos}{RGB}{180,235,180}
\definecolor{deltayellow}{RGB}{255,255,200}
\definecolor{deltalightneg}{RGB}{250,180,180}
\definecolor{deltadarkneg}{RGB}{220,80,80}

\newcolumntype{M}[1]{>{\centering\arraybackslash}m{#1}}
\usepackage{float}
\floatstyle{ruled}
\newfloat{algorithm}{htbp}{loa}
\floatname{algorithm}{Algorithm}
\floatstyle{plain}
\usepackage{placeins}
\usepackage{tikz}
\usetikzlibrary{positioning,shapes,arrows,arrows.meta,calc,fit,tikzmark}
\usepackage{amsmath,amsfonts,bm, bbm,leftindex}
\usepackage{multirow}
\usepackage{comment}
\usepackage{lipsum}
\usepackage[para]{threeparttable}

\makeatletter
\newcommand{\namingnote}[1]{%
  \begingroup
    \renewcommand{\thefootnote}{}%
    \renewcommand{\@makefntext}[1]{\vspace{3pt}\noindent##1}%
    \footnotetext{\normalfont\small #1}%
  \endgroup
}
\makeatother

\newcommand{\policyheading}[1]{{\bfseries\boldmath #1}}

\def\eqref#1{equation~\ref{#1}}

\def\1{\bm{1}}

\DeclareMathAlphabet{\mathsfit}{\encodingdefault}{\sfdefault}{m}{sl}
\SetMathAlphabet{\mathsfit}{bold}{\encodingdefault}{\sfdefault}{bx}{n}

\makeatletter
\let\save@mathaccent\mathaccent
\newcommand*\if@single[3]{%
  \setbox0\hbox{${\mathaccent"0362{#1}}^H$}%
  \setbox2\hbox{${\mathaccent"0362{\kern0pt#1}}^H$}%
  \ifdim\ht0=\ht2 #3\else #2\fi
  }
\newcommand*\rel@kern[1]{\kern#1\dimexpr\macc@kerna}
\newcommand*\widebar[1]{\@ifnextchar^{{\wide@bar{#1}{0}}}{\wide@bar{#1}{1}}}
\newcommand*\wide@bar[2]{\if@single{#1}{\wide@bar@{#1}{#2}{1}}{\wide@bar@{#1}{#2}{2}}}
\newcommand*\wide@bar@[3]{%
  \begingroup
  \def\mathaccent##1##2{%
    \let\mathaccent\save@mathaccent
    \if#32 \let\macc@nucleus\first@char \fi
    \setbox\z@\hbox{$\macc@style{\macc@nucleus}_{}$}%
    \setbox\tw@\hbox{$\macc@style{\macc@nucleus}{}_{}$}%
    \dimen@\wd\tw@
    \advance\dimen@-\wd\z@
    \divide\dimen@ 3
    \@tempdima\wd\tw@
    \advance\@tempdima-\scriptspace
    \divide\@tempdima 10
    \advance\dimen@-\@tempdima
    \ifdim\dimen@>\z@ \dimen@0pt\fi
    \rel@kern{0.6}\kern-\dimen@
    \if#31
      \overline{\rel@kern{-0.6}\kern\dimen@\macc@nucleus\rel@kern{0.4}\kern\dimen@}%
      \advance\dimen@0.4\dimexpr\macc@kerna
      \let\final@kern#2%
      \ifdim\dimen@<\z@ \let\final@kern1\fi
      \if\final@kern1 \kern-\dimen@\fi
    \else
      \overline{\rel@kern{-0.6}\kern\dimen@#1}%
    \fi
  }%
  \macc@depth\@ne
  \let\math@bgroup\@empty \let\math@egroup\macc@set@skewchar
  \mathsurround\z@ \frozen@everymath{\mathgroup\macc@group\relax}%
  \macc@set@skewchar\relax
  \let\mathaccentV\macc@nested@a
  \if#31
    \macc@nested@a\relax111{#1}%
  \else
    \def\gobble@till@marker##1\endmarker{}%
    \futurelet\first@char\gobble@till@marker#1\endmarker
    \ifcat\noexpand\first@char A\else
      \def\first@char{}%
    \fi
    \macc@nested@a\relax111{\first@char}%
  \fi
  \endgroup
}
\makeatother

\definecolor{engineaisilver}{HTML}{9FA0A0}
\newcommand{\rSimTop}{\arrayrulecolor{engineaicolor}\toprule[0.9pt]\arrayrulecolor{engineaisilver}}
\newcommand{\rSimBottom}{\arrayrulecolor{engineaigray}\bottomrule\arrayrulecolor{black}}

\newcommand{\red}[1]{#1}
\newcommand{\benchrev}[1]{#1}
\newcommand{\rev}[1]{#1}
\newenvironment{revblock}{}{}

\colorlet{engineaicolor}{black}
\colorlet{engineaigray}{black}
\hypersetup{hidelinks}
\renewcommand{\rSimTop}{\toprule}
\renewcommand{\rSimBottom}{\bottomrule}

\usepackage{amsmath}
\usepackage{marvosym}
\usepackage[normalem]{ulem}
\usepackage{multirow}

\newcommand{\cmark}{\ding{51}}
\newcommand{\xmark}{\ding{55}}
\usepackage{pifont}
\usepackage{fontawesome5}
\usepackage{graphicx}

\newcommand{\ourBench}{AWKN-Mark\xspace}
\newcommand{\ourPolicy}{Awaken-HI\xspace}
\renewcommand{\reportwebsite}{https://engineai-robotics.github.io/Awaken}
\newcommand{\markDatasetURL}{https://huggingface.co/datasets/EngineAI-Embodied/Awaken-Human-Sim}
\definecolor{markLinkBlue}{HTML}{0066FF}
\newcommand{\markResource}[4]{%
  \mbox{#1\enspace #2:\ifthenelse{\equal{#3}{}}{}{%
    \nobreakspace\href{#3}{\textcolor{markLinkBlue}{#4}}}}%
}
\DeclareRobustCommand{\markResources}{%
  \markResource{\faGlobe}{Project Page}{\reportwebsite}{\ourBench}\qquad
  \markResource{\faDatabase}{Dataset}{\markDatasetURL}{Awaken-Human-Sim}%
}

\newcommand{\markCell}[1]{\raisebox{-.5\height}[10.5pt][10.5pt]{#1}}
\newcommand{\markPartners}{%
  \vbox{\offinterlineskip
    \hbox to 292pt{%
      \markCell{\includegraphics[height=21pt]{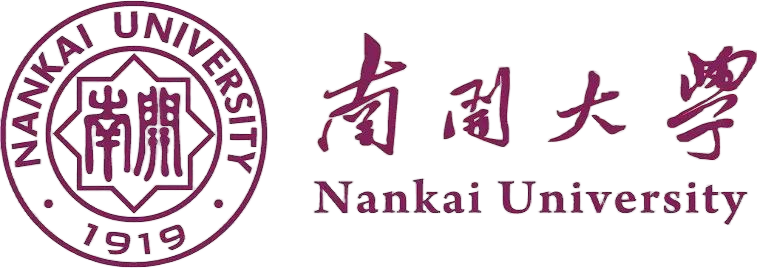}}\hfil
      \markCell{\includegraphics[height=21pt]{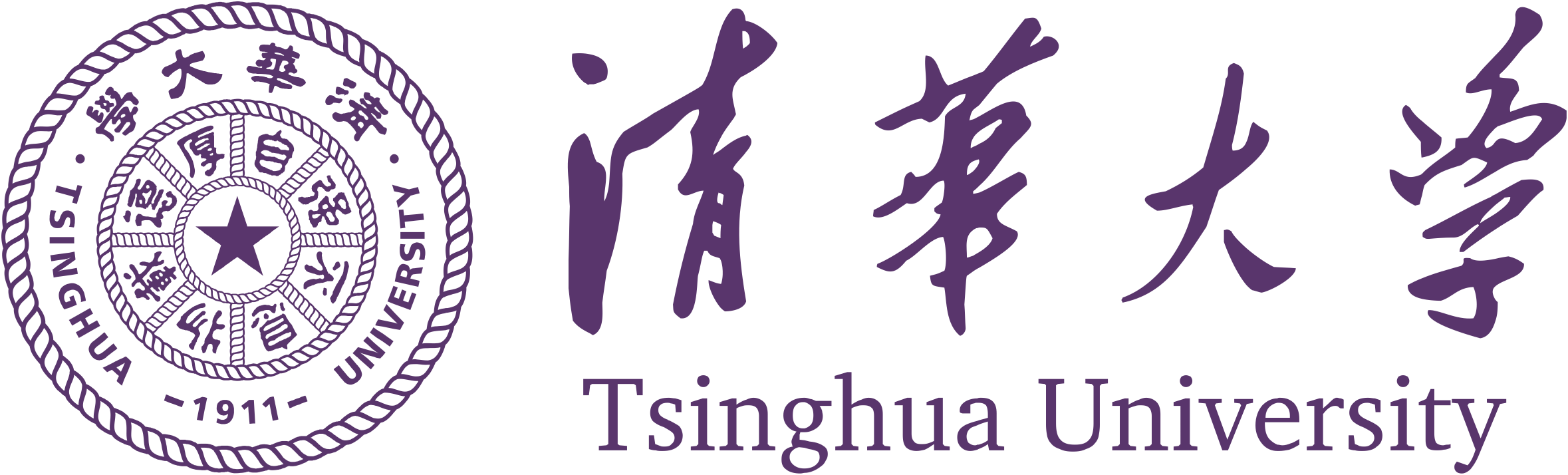}}\hfil
      \markCell{\includegraphics[height=21pt]{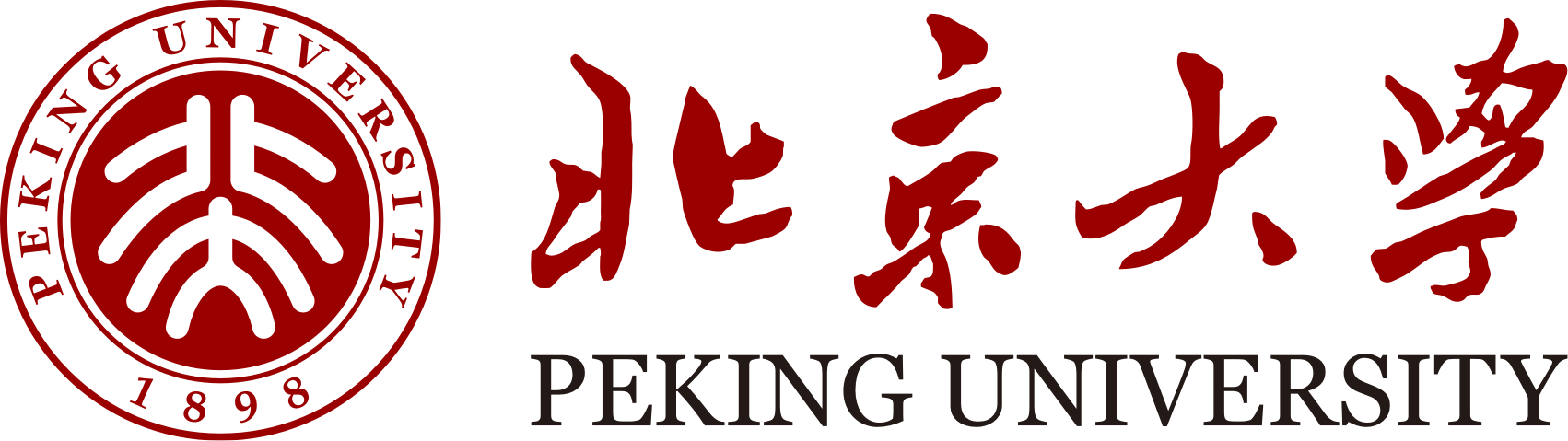}}\hfil
      \markCell{\includegraphics[height=21pt]{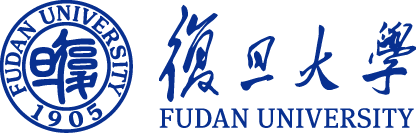}}%
    }%
    \kern6pt
    \hbox to 292pt{%
      \makebox[96pt]{\markCell{\includegraphics[height=22pt]{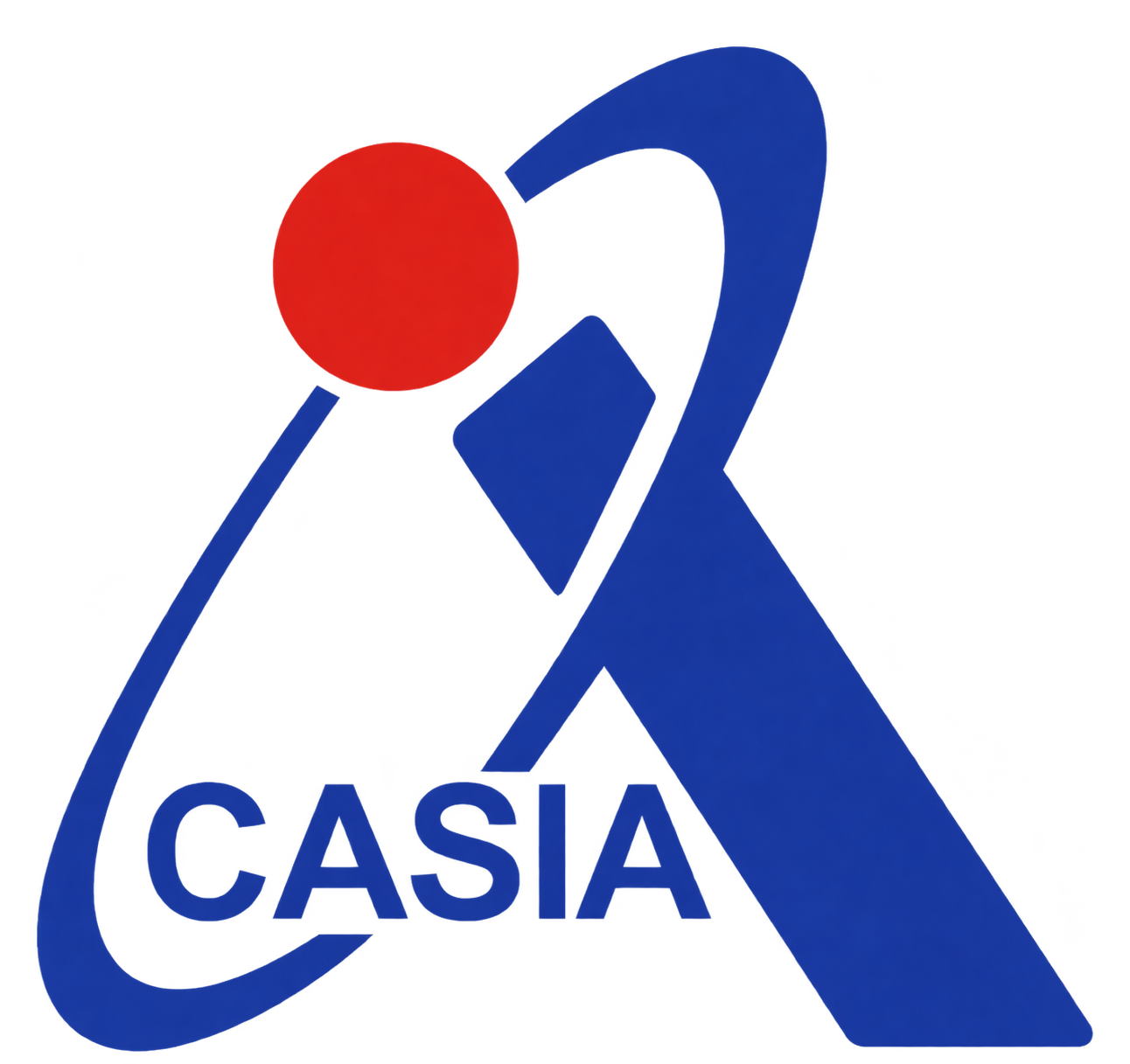}}}\hfil
      \makebox[96pt]{\markCell{\includegraphics[width=77pt]{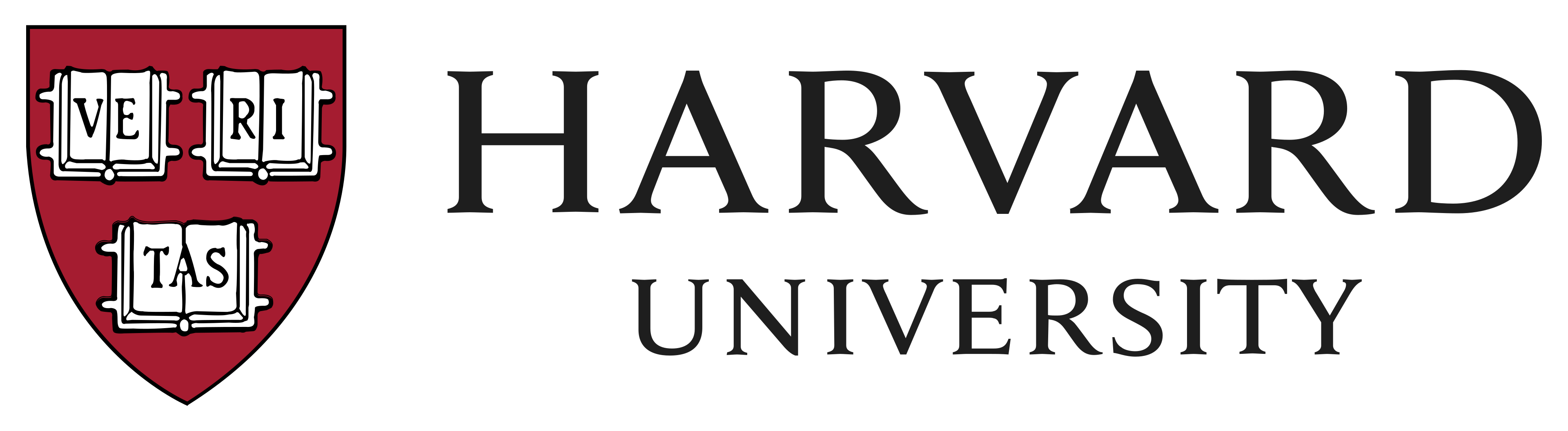}}}\hfil
      \makebox[96pt]{\markCell{\includegraphics[trim=12bp 100bp 8bp 52bp,clip,height=25pt]{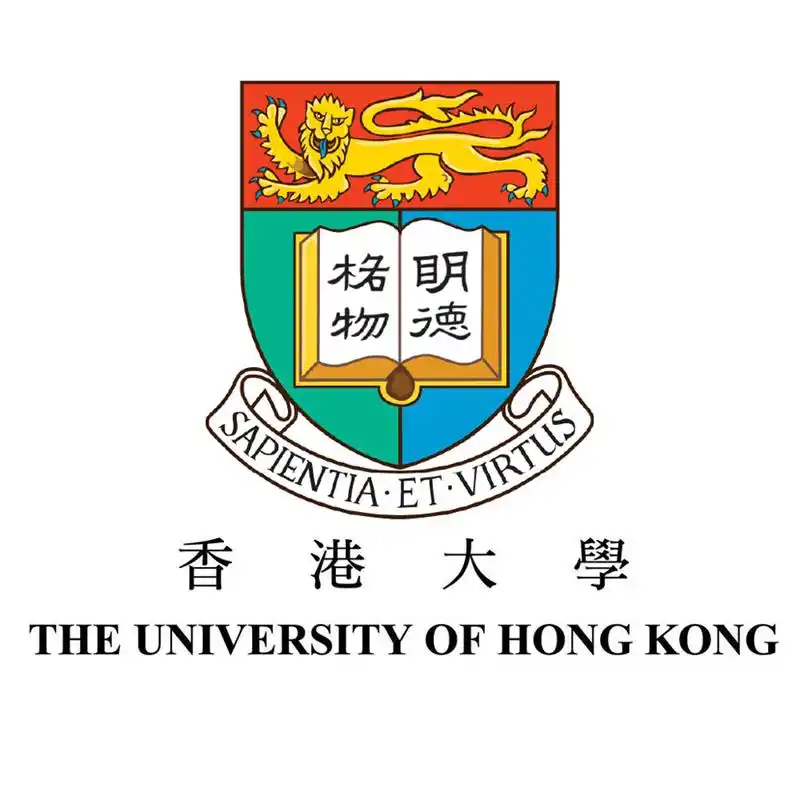}}}%
    }%
  }%
}
\newcommand{\markAtCenter}[1]{\raisebox{\dimexpr 15pt-.5\height+.5\depth\relax}[33pt][0pt]{#1}}
\fancypagestyle{markfirst}[firststyle]{%
  \renewcommand{\headrule}{\vbox to 0pt{\kern5pt\color{gray}\DefaultHeadRule\vss}}%
  \fancyhead[L]{%
    \ifthenelse{\boolean{logo}}{%
      \markAtCenter{\includegraphics[width=108pt]{\reportlogo}}%
      \hspace{10pt}\markAtCenter{\textcolor{black!20}{\rule{.4pt}{36pt}}}\hspace{10pt}%
      \markAtCenter{\markPartners}%
    }{}%
  }%
  \fancyhead[R]{\markAtCenter{\footerfont\itshape\monthyeardate\today}}%
}

\usepackage[nameinlink]{cleveref}
\crefname{equation}{Eq.}{Eqs.}
\crefname{figure}{Fig.}{Figs.}
\crefname{section}{Sec.}{Sec.}
\crefname{appendix}{App.}{App.}
\crefname{table}{Tab.}{Tabs.}
\crefname{algorithm}{Algo}{Algo}
\crefname{thm}{Thm}{Thm}
\Crefname{thm}{Thm}{Thm}
\crefname{prop}{Prop}{Prop}

\makeatletter
\newcommand{\crefnames}[3]{%
  \@for\next:=#1\do{%
    \expandafter\crefname\expandafter{\next}{#2}{#3}%
  }%
}
\makeatother

\title{AWKN-Mark: A Stage-Level Benchmark for Whole-Body Humanoid Loco-Manipulation with Real-to-Sim Validation}

\newcommand{\markCore}{\raisebox{-.29em}{\scalebox{1.4}{\fontfamily{ptm}\selectfont *}}}
\newcommand{\markAuthor}[2]{\mbox{\textbf{#1}\textsuperscript{#2}}}
\newcommand{\markAffiliation}[2]{\mbox{\textsuperscript{#1}\textbf{#2}}}
\newcommand{\markAuthors}{%
  \parbox[t]{\linewidth}{%
    \vspace{-12pt}%
    \normalfont\linespread{1}\fontsize{10}{13}\selectfont
    \markAuthor{Haoyin Fan}{1,\markCore}\hfill
    \markAuthor{Yifan Zhang}{1,\markCore}\hfill
    \markAuthor{Xu Yang}{1,\markCore}\hfill
    \markAuthor{Zilong Huang}{1,\markCore}\hfill
    \markAuthor{Xianyu Shu}{1,\markCore}\hfill
    \markAuthor{Longtao Zeng}{1,\markCore}\par
    \markAuthor{Hao Chen}{1}\hfill
    \markAuthor{Mengjun Chao}{1}\hfill
    \markAuthor{Boren Jiang}{1}\hfill
    \markAuthor{Ke Tang}{1}\hfill
    \markAuthor{Yucheng Zhang}{1}\hfill
    \markAuthor{Shuiqi Cheng}{1}\par
    \markAuthor{Jiarong Feng}{1}\hfill
    \markAuthor{Kai Wang}{1}\hfill
    \markAuthor{Zilong Zhang}{1}\hfill
    \markAuthor{Yi Liu}{1}\hfill
    \markAuthor{Jian Yin}{1}\hfill
    \markAuthor{Tianyuan Wei}{1}\par
    \markAuthor{Chujie Qin}{1}\hfill
    \markAuthor{Jingbo Gong}{1}\hfill
    \markAuthor{Qibin Hou}{2}\hfill
    \markAuthor{Han Qi}{3}\hfill
    \markAuthor{Shengsheng Qian}{4}\hfill
    \markAuthor{Li Zhang}{7}\par
    \markAuthor{Peng Lu}{8}\hfill
    \markAuthor{Chao Yu}{6}\hfill
    \markAuthor{Daquan Zhou}{5}\hfill
    \markAuthor{Liyun Li}{1}\hfill
    \markAuthor{Xuanyi Li}{1,\markCore,\textdagger}\par
    \vspace{4pt}
    \fontsize{8}{11}\selectfont
    \begin{tabular*}{\linewidth}[t]{@{\extracolsep{\fill}}llll@{}}
      \markAffiliation{1}{EngineAI} &
      \markAffiliation{2}{Nankai University} &
      \markAffiliation{3}{Harvard University} &
      \markAffiliation{4}{CASIA} \tabularnewline
      \markAffiliation{5}{Peking University} &
      \markAffiliation{6}{Tsinghua University} &
      \markAffiliation{7}{Fudan University} &
      \markAffiliation{8}{The University of Hong Kong}
    \end{tabular*}\par
    \vspace{3pt}
    \markAffiliation{\markCore}{Core Contributors}\quad
    \markAffiliation{\textdagger}{Project Lead}\par
    \vspace{2pt}
    {\centering\fontsize{10}{13}\selectfont\markResources\par}%
  }%
}
\author{\markAuthors}

\usepackage[numbers,sort&compress]{natbib}
\setcitestyle{numbers}

\renewcommand*{\backref}[1]{}
\renewcommand*{\backrefalt}[4]{}

\begin{document}
\begingroup
  \setlength{\parskip}{0pt}
  \setlength{\topsep}{0pt}
  \setlength{\intextsep}{4pt}
  \captionsetup{font=footnotesize,skip=5pt}
  \maketitle
  \thispagestyle{markfirst}
  \namingnote{AWKN is an abbreviation of ``Awaken,'' the prefix used in \mbox{\ourPolicy}~\cite{engineai2026awakenhi}.}
  \vspace{-18pt}
  \begin{figure}[H]
  \centering
  \includegraphics[width=.95\linewidth]{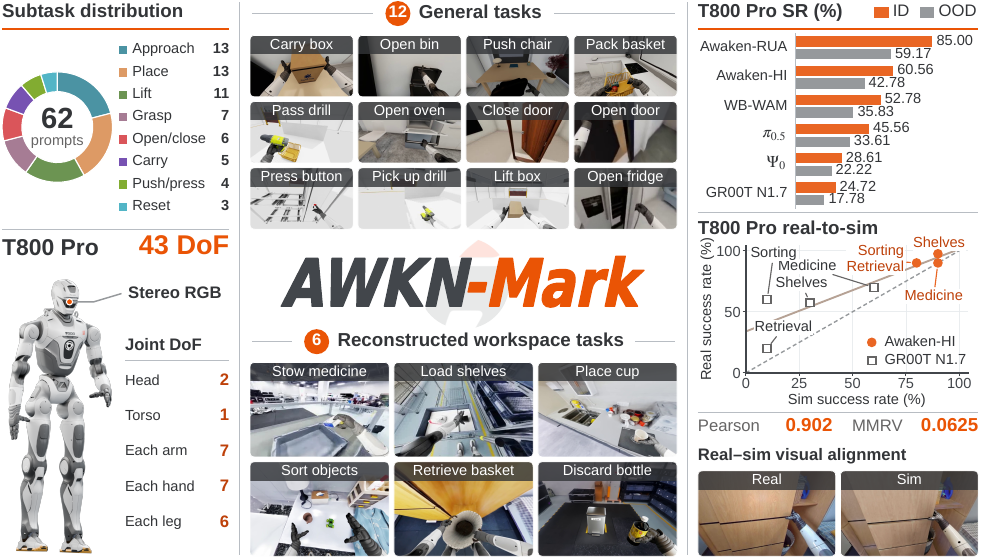}
  \caption{\red{\textbf{Overview of \ourBench.}
    We evaluate six methods on the 43-DoF T800 Pro across 18 tasks and 62 stages.
    Bars show ID and OOD success rates. The scatter plot compares simulated and real scores
    for four tasks, averaging four stage ranges for shelf loading.
    The dashed line marks equality. The solid regression line, Pearson correlation and
    MMRV~\cite{li2025simpler} use all eight policy--task pairs (Figure~\ref{fig:real2sim-agreement}).}}
  \label{fig:teaser}
\end{figure}

\renewcommand{\absfont}{\bfseries\linespread{1}\fontsize{9.5}{11.5}\selectfont}
\begin{abstract}
\red{Humanoids must coordinate locomotion, balance, and object manipulation
throughout long-horizon tasks. To guide policy improvement and selection,
simulation benchmarks must reveal differences in performance that whole-task
success rates obscure and reflect how policies compare on real robots.
We introduce \mbox{\ourBench}, the first diagnostic simulation benchmark for
whole-body loco-manipulation on the EngineAI T800~Pro. It comprises 18
tasks, 62 scored stages, and 1,800 teleoperated demonstrations. The
evaluator automatically advances to the next instruction when the robot
meets the physical criteria for stage completion, enabling fine-grained
evaluation without interrupting task execution.
We evaluated six methods in 4,320 simulation trials. In 48 of 61 pairwise
comparisons with identical whole-task success rates, mean stage scores
revealed differences in how far the methods progressed.
Under shifted initial conditions, all six methods showed larger drops in
completion rates for grasp adjustment and object placement than for approach
and alignment.
We calibrated the simulator against real-world measurements and conducted a
zero-shot real-to-sim evaluation of \mbox{\ourPolicy} and \mbox{GR00T N1.7}.
Simulation preserved their real-world ranking on all four tasks. For
\mbox{\ourPolicy}, simulated scores were within 10 percentage points of
real-world scores on every task.
\mbox{\ourBench} enables researchers to evaluate humanoid loco-manipulation
at scale, identify which skills need improvement, and screen policies for
real-world deployment.}
\end{abstract}

  \vspace{-9pt}
  \abscontent
\endgroup

\section{Introduction}
\label{sec:introduction}

\begingroup
Comparing humanoid policies on long-horizon tasks requires repeated trials
under consistent conditions. On a real robot, restoring objects and
resetting the robot after each attempt limits the number of trials.
Simulation makes such comparisons practical at scale, but the value of
the results depends on what the benchmark measures and how closely
simulation reflects performance on the robot.

Consider two policies that fail every shelf-loading trial. One never
lifts the part. The other carries it to the shelf but fails to place it.
Scoring intermediate goals distinguishes these outcomes~\cite{guo2026humanoiddojo,zhu2026locoman,zuo2026humanoidworld}.
A separate choice is how much guidance to give the policy. A single
task instruction leaves the policy to decide what to do next.
Providing the current stage instruction lets us examine how well it
executes each step as the consequences of earlier actions accumulate.

For policy selection, we also need to know whether simulation preserves
the relative performance of policies deployed on the robot~\cite{li2025simpler}.
Visual observations, actuator dynamics and contact behavior can differ
across environments. Policy rankings can also reverse~\cite[Table~10]{yang2026zerohlm}.
This motivates testing the same policies in both environments after
calibrating the simulator against real measurements.

\begin{table}[H]
  \centering
  \small
  \setlength{\tabcolsep}{3.8pt}
  \renewcommand{\arraystretch}{1.14}
  \caption[Comparison of humanoid loco-manipulation benchmarks]{\textbf{Comparison of humanoid loco-manipulation benchmarks.}
    Counts refer to the listed task sets and their standard instruction sequences.
    Stage evaluation covers scoring and intermediate starts in released code.
    Real--sim columns indicate whether studies report calibration or compare policy rankings.}
  \label{tab:benchmark-comparison}
  \begin{tabularx}{\linewidth}{@{}Xcccccc@{}}
    \toprule
    \multirow{2}{*}{\textbf{Task set}} & \multicolumn{2}{c}{\textbf{Scope}} &
    \multicolumn{2}{c}{\textbf{Stage evaluation}} &
    \multicolumn{2}{c}{\textbf{Real--sim validation}} \\
    \cmidrule(lr){2-3}\cmidrule(lr){4-5}\cmidrule(l){6-7}
    & Robot & Tasks / Instructions & Scoring & Intermediate starts & Calibration & Ranking \\
    \midrule
    SIMPLE~\cite{wei2026simple} & G1 & 21 / 21 & \xmark & \xmark & \xmark & \xmark \\
    LocoMan-Base~\cite{zhu2026locoman} & G1 & 36 / 36 & \cmark & \xmark & \xmark & \xmark \\
    OpenHLM (HLM-12)~\cite{hu2026openhlm} & G1 & 12 / 12 & \xmark & \xmark & \xmark & \xmark \\
    Zero-HLM~\cite{yang2026zerohlm} & G1 & 3 / 3 & \xmark & \xmark & \xmark & \cmark \\
    HumanoidDojo-Main~\cite{guo2026humanoiddojo} & G1 & 40 / 40 & \cmark & \xmark & \xmark & \xmark \\
    Humanoid World~\cite{zuo2026humanoidworld} & G1 & 22 / 22 & \cmark & \xmark & \cmark & \cmark \\
    \midrule
    \textbf{\ourBench (Ours)} & \textbf{T800 Pro} & \textbf{18 / 62} & \cmark & \cmark & \cmark & \cmark \\
    \bottomrule
  \end{tabularx}
\end{table}

Several benchmarks score multiple stages under one task instruction
(Table~\ref{tab:benchmark-comparison}). We introduce \ourBench for whole-body
loco-manipulation on the EngineAI T800 Pro (Figure~\ref{fig:teaser}).
Each stage pairs an instruction with physical completion criteria.
When the robot meets those criteria, the evaluator updates the instruction
without resetting the robot or scene. Later stages can require the robot
to maintain earlier results, such as keeping a part on the shelf.

Across six methods, success rates were lower on longer tasks under both
in-distribution (ID) and out-of-distribution (OOD) initial conditions.
Stage records revealed differences even between methods that failed
every trial on a task. In a separate zero-shot evaluation, simulation
preserved the ordering of two deployed policies on four tasks but
often underestimated their success rates.

\Needspace{10\baselineskip}
Our contributions are threefold.
\linespread{1}\selectfont
\begin{itemize}[leftmargin=1.5em,nosep]
  \item We introduce \mbox{\ourBench}, the first simulation benchmark for
  whole-body loco-manipulation on the \mbox{EngineAI} T800~Pro. It includes 18
  tasks, 62 scored stages, and 1,800 teleoperated demonstrations. By
  coupling physical stage completion criteria with automatic instruction
  updates, \mbox{\ourBench} enables fine-grained evaluation during
  continuous task execution.
  \item Across 4,320 continuous, stage-guided trials with six methods, we
  reveal differences in progress that whole-task success rates obscure,
  identify where policies fail, and characterize how different manipulation
  skills generalize to changes in initial conditions.
  \item We establish a real-to-sim calibration and validation protocol
  grounded in measurements from the real robot. In zero-shot evaluations,
  simulation preserved the real-world ranking of \mbox{\ourPolicy} and
  \mbox{GR00T N1.7} on all four tasks, supporting its use for policy
  screening before deployment.
\end{itemize}
\endgroup

\section{Related Work}
\label{sec:related-work}

\begingroup
\subsection{Whole-Body Loco-Manipulation}
\label{sec:related-loco-manipulation}
Reinforcement learning enables humanoids to track human motion
while balancing~\cite{liao2025beyondmimic,luo2026sonic}.
Whole-body teleoperation and first-person recordings of human activity
provide examples of how to coordinate steps, posture, and grip during
manipulation~\cite{hu2026openhlm,engineai2026awakenhi}.

Vision-language-action models (VLAs) map visual observations and
instructions to robot actions~\cite{jiang2026wholebodyvla,hu2026openhlm,engineai2026awakenhi}.
World action models (WAMs) use learned video dynamics to predict
motion~\cite{zheng2026motionwam,qin2026wbwam}.
Other approaches use agents to plan sequences of poses~\cite{chen2026kino}
or generate control programs~\cite{huang2026rax,wang2026pyruareal}.
Comparing these approaches requires common tasks and consistent
control and evaluation protocols.

\subsection{Benchmarks for Humanoid Loco-Manipulation}
\label{sec:related-humanoid-benchmarks}
Manipulation benchmarks have expanded from single-arm and bimanual
tabletop tasks~\cite{liu2023libero,chen2026robodojo} to mobile manipulation
in homes~\cite{nasiriany2024robocasa,behavior2025challenge}.
Humanoid benchmarks also test balance and lower-body
coordination~\mbox{\cite{sferrazza2024humanoidbench,wang2026humanoidarena,wei2026simple}}.
Recent suites extend this evaluation to long sequences of interactions
in diverse workspaces~\cite{zhu2026locoman,guo2026humanoiddojo,zuo2026humanoidworld}.

These benchmarks differ in how they assess intermediate skills.
LocoMan and HumanoidDojo score progress within a task~\cite{zhu2026locoman,guo2026humanoiddojo}.
Zero-HLM also reports separate tests of individual skills~\cite[Table~13]{yang2026zerohlm}.
In \ourBench, the same physical criteria govern both stage credit and
the instructions supplied during continuous execution.

To assess simulation fidelity, researchers align visual observations,
control, and object dynamics with real measurements~\mbox{\cite{sedlacek2026realm,zhang2026softbody,zuo2026humanoidworld}}
and compare success rates and policy rankings across
domains~\mbox{\cite{li2025simpler,yang2026zerohlm,zuo2026humanoidworld}}.
\endgroup

\section{The \ourBench Benchmark}
\label{sec:benchmark}

\begingroup
\setlength{\intextsep}{5pt plus 1pt minus 1pt}
\setlength{\parskip}{4pt plus 1pt minus 1pt}
\captionsetup{skip=4pt}
\benchrev{\ourBench defines 62 scored stages across 18 tasks. Each stage pairs a language instruction
with a physical completion rule. We record both the outcome of each trial and the stages completed.
In basket retrieval (Figure~\ref{fig:benchmark-overview}), lifting the basket with one hand
and securing the second handle earn separate credit.}

\begin{figure}[H]
  \centering
  \includegraphics[width=\textwidth]{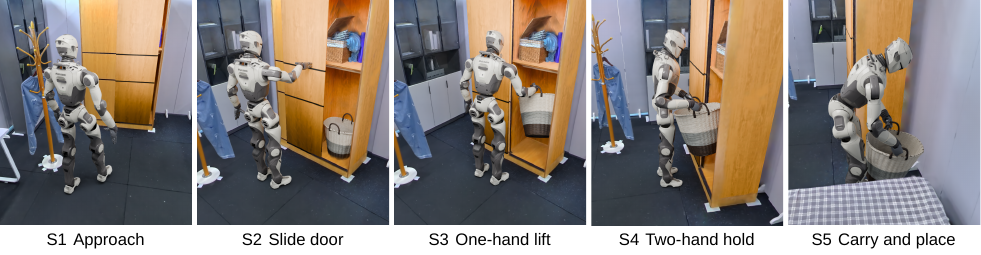}
  \caption[Basket retrieval in five scored stages]{\benchrev{\textbf{Basket retrieval in five scored stages.}
    Each panel illustrates one stage, re-rendered from a recorded simulation state
    in the same successful policy rollout.}}
  \label{fig:benchmark-overview}
\end{figure}

\Needspace{8\baselineskip}
\subsection[Task Suite and Capability Coverage]{\benchrev{Task Suite and Capability Coverage}}
\label{sec:task-coverage}

\benchrev{We group tasks by their overall goal and stages by the main action in each instruction.
The four task categories are transfer and placement, pickup and retrieval, opening and closing,
and pushing and pressing. Figure~\ref{fig:stage-sequences} shows how tasks combine stages from
eight action families, which we use to compare stage completion rates
in Section~\ref{sec:benchmark-results}.}

\benchrev{The two drill tasks illustrate how the same action serves different goals.
In \emph{Pick up drill}, the robot earns separate credit for grasping the drill and for
lifting it and holding it steady. In \emph{Pass drill}, a single stage combines the grasp and lift.
The robot must then switch hands, walk to a basket and place the drill inside.
Both lifts belong to the same action family.}

\begin{figure}[H]
  \centering
  \includegraphics[width=\linewidth]{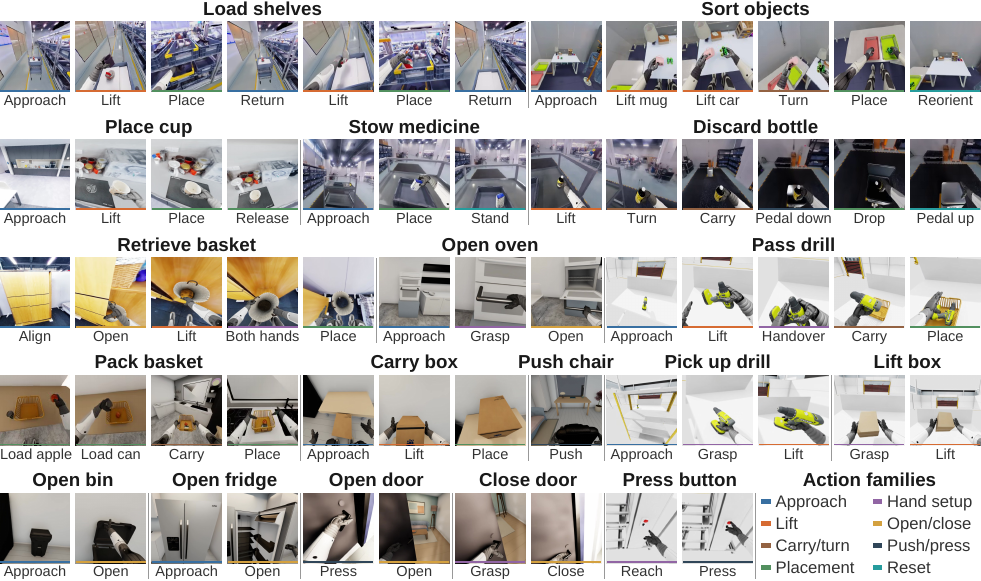}
  \caption[Stage sequences for all 18 tasks]{\benchrev{\textbf{Stage sequences.}
    Each task shows one demonstration, read left to right. The first six use reconstructed workspaces.
    Colors mark action families. Appendix~\ref{app:stage-criteria} gives the scoring criteria.}}
  \label{fig:stage-sequences}
\end{figure}

\subsection[Simulation Platform and Demonstrations]{\benchrev{Simulation Platform and Demonstrations}}
\label{sec:world-reset}
\label{sec:teleop-pipeline}
\label{sec:demonstration-distribution}

\benchrev{We evaluate the T800 Pro on 12 tasks in hand-built environments and six in reconstructed
workspaces. In the latter, we align collision meshes and interactive objects with surfaces
reconstructed using 3D Gaussian splatting. For most tasks, in-distribution (ID) trials use the same initial position ranges as
demonstration collection. Out-of-distribution (OOD) trials typically sample the starting
positions of the robot, interactive objects or both over a wider area.}

\benchrev{During collection, the operator views stereo images in a PICO headset and follows
the stage instruction supplied by the benchmark. General Motion Retargeting (GMR) maps body
motion to robot reference poses. Two handheld controllers independently open and close the robot's hands.}

\benchrev{During stage-guided evaluation, a vision-language-action (VLA) policy predicts an action
sequence from a first-person image, the robot state and the current instruction. We decode and
resample the actions at 50\,Hz for the same whole-body tracking (WBT), wrist and hand
controllers used in teleoperation (Figure~\ref{fig:benchmark-system}).}

\begin{figure}[H]
  \centering
  \includegraphics[width=\linewidth]{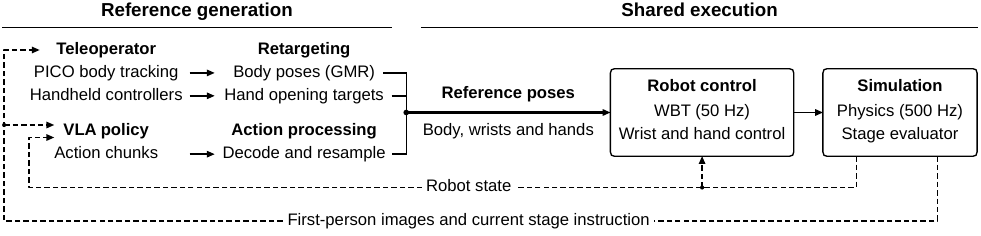}
  \caption[Shared execution during collection and evaluation]{\benchrev{\textbf{Shared execution in teleoperation and VLA evaluation.}
    Each rollout uses one source of reference poses. Dashed arrows indicate feedback.}}
  \label{fig:benchmark-system}
\end{figure}

\benchrev{Each demonstration pairs stereo images with robot states, action targets and stage
instructions. The dataset contains 1,800 demonstrations spanning about nine hours
and 972,320 stereo pairs. We split the data into 1,620 training and 180 held-out
demonstrations, with 90 and 10 per task, respectively.}

\subsection[Closed-Loop Evaluation and Stage-Level Scoring]{\benchrev{Closed-Loop Evaluation and Stage-Level Scoring}}
\label{sec:benchmark-runtime}
\label{sec:stage-scoring}

\benchrev{\textbf{Continuous execution.}
After each control step, the evaluator determines task progress from the simulated state.
In stage-guided trials, it selects the instruction for the active stage. If the instruction
changes, the system discards any unexecuted actions and queries the policy again with the
latest observation. The robot and scene retain their physical
state across stage transitions, so earlier actions affect later stages.
Selected tasks also support starting from an intermediate state to test a specific skill.}

\benchrev{\textbf{Stage completion and validity.}
Each stage has physical completion criteria that can involve spatial relations, contacts
and motion stability. Some conditions must hold for a minimum duration to exclude brief fluctuations.
When the outcome of an earlier stage must persist, the evaluator monitors it over a specified
interval or checks it again at a later stage. If the condition no longer holds, the evaluator
may block completion of a later stage, revoke credit for the affected stages and allow a retry,
or end the trial in failure. Appendix~\ref{app:stage-criteria} lists each stage's criteria and validity rules.}

\benchrev{\textbf{Task success and stage score.}
Success rate (SR) measures how often a policy completes the entire task.
Mean stage score (SS) averages the percentage of stages credited at the end of each trial.
For trial \(i\) with \(K_i\) scored stages, \(y_i \in \{0,1\}\) indicates task success and
\(b_{ij} \in \{0,1\}\) indicates whether stage \(j\) is credited at termination.
We weight stages equally within each trial and report both metrics over \(N\) full-task trials.}
\begingroup
\setlength{\abovedisplayskip}{5pt}
\setlength{\belowdisplayskip}{5pt}
\begin{equation}
  \mathrm{SR} = \frac{100}{N}\sum_{i=1}^{N} y_i,
  \qquad
  \mathrm{SS}_i = \frac{100}{K_i}\sum_{j=1}^{K_i} b_{ij},
  \qquad
  \mathrm{SS} = \frac{1}{N}\sum_{i=1}^{N}\mathrm{SS}_i .
  \label{eq:stage-score}
\end{equation}
\endgroup

\endgroup

\section{Experiments}
\label{sec:experiments}

\subsection[Experimental Setup]{\benchrev{Experimental Setup}}
\label{sec:exp-setup}

\begingroup
\setlength{\intextsep}{7pt plus 1pt minus 1pt}
\captionsetup{skip=5pt}

\benchrev{\textbf{Evaluated methods.}
We tested four vision-language-action models,
\ourPolicy, \(\pi_{0.5}\), \(\Psi_0\) and \mbox{GR00T N1.7}%
~\cite{engineai2026awakenhi,pi2025pi05,wei2026psi0,nvidia2026gr00t17}.
WB-WAM~\cite{qin2026wbwam} is a world action model.
We fine-tuned all five models on the same 1,615 demonstrations
(Appendix~\ref{app:task-results}) for 40,000 updates. For
\mbox{Awaken-RUA}, a coding agent developed a controller for each task
without demonstrations~\cite{huang2026rax,wang2026pyruareal}. We froze
the controllers before evaluation.}

\benchrev{\textbf{Evaluation protocol.}
Each trial starts at the first stage and follows the guidance in
Section~\ref{sec:benchmark-runtime}. For each task and condition (ID or OOD), the protocol
specifies 20 matched starts and a common time limit (Appendix~\ref{app:task-results}). We report
4,320 trials across six methods on the simulated T800 Pro. We weight tasks equally for SR and SS.
Normalized time measures the fraction of the time limit used, charging
failures the full limit (Appendix~\ref{app:completion-times}).}

\subsection[Main Results]{\benchrev{Main Results}}
\label{sec:main-results}

\begin{table}[H]
  \centering
  \small
  \renewcommand{\arraystretch}{1.06}
  \caption{\red{\textbf{T800 Pro leaderboard under stage guidance.}
    Each method runs 360 trials per condition. Bold marks the best value
    in each column.}}
  \label{tab:benchmark}
  \begin{tabular*}{\linewidth}{@{\extracolsep{\fill}}lrrrrrr@{}}
\toprule
\multirow{2}{*}{\textbf{Method}} & \multicolumn{3}{c}{\textbf{ID}} & \multicolumn{3}{c}{\textbf{OOD}} \\
\cmidrule(lr){2-4}\cmidrule(l){5-7}
 & \textbf{SR}\,\(\uparrow\) & \textbf{SS}\,\(\uparrow\) & \textbf{Norm. time}\,\(\downarrow\) & \textbf{SR}\,\(\uparrow\) & \textbf{SS}\,\(\uparrow\) & \textbf{Norm. time}\,\(\downarrow\) \\
\midrule
\textbf{Awaken-RUA} & \textbf{85.00\%} & \textbf{92.56} & \textbf{0.735} & \textbf{59.17\%} & \textbf{71.70} & \textbf{0.823} \\
Awaken-HI & 60.56\% & 71.99 & 0.771 & 42.78\% & 56.74 & 0.853 \\
WB-WAM & 52.78\% & 64.77 & 0.847 & 35.83\% & 48.09 & 0.905 \\
$\pi_{0.5}$ & 45.56\% & 62.35 & 0.842 & 33.61\% & 48.04 & 0.889 \\
$\Psi_0$ & 28.61\% & 45.80 & 0.911 & 22.22\% & 37.06 & 0.939 \\
GR00T N1.7 & 24.72\% & 45.32 & 0.921 & 17.78\% & 36.31 & 0.950 \\
\bottomrule
\end{tabular*}

\end{table}

\red{\textbf{Overall performance.}
\mbox{Awaken-RUA} led on SR and SS under both conditions
(Table~\ref{tab:benchmark}). Among learned policies, \ourPolicy ranked
first on all three metrics. Only \mbox{Awaken-RUA} and \ourPolicy
succeeded at least once on every ID task.}

\red{\textbf{Performance across tasks.}
Under ID conditions, \mbox{Awaken-RUA} achieved 70\% success on shelf
loading, while no learned policy exceeded 5\%. On medicine storage,
WB-WAM and \ourPolicy achieved 80\% and 75\%, compared with 20\% for
\mbox{Awaken-RUA} (Table~\ref{tab:benchmark-per-task}).}

\red{\textbf{Generalization to shifted initial conditions.}
SR and SS fell for all six methods under OOD resets. The changes varied by
task. For example, \ourPolicy maintained 100\% success on box carrying
but fell from 60\% to zero on basket packing (Table~\ref{tab:benchmark-per-task}).}

\benchrev{\textbf{Execution efficiency.}\label{sec:execution-efficiency}
On successful ID trials, \ourPolicy finished faster on average
than \mbox{Awaken-RUA} on 12 of 18 tasks (Table~\ref{tab:task-times}). For example, both succeeded
in all 20 box-carrying trials, averaging 7.26\,s and 9.32\,s, respectively.
With failures charged the full time limit, \mbox{Awaken-RUA} had the
lowest normalized time under both conditions.}

\benchrev{\textbf{Task duration.}
All six methods had lower success rates on the seven longer tasks
(median demonstration duration of at least 10\,s) than on the eleven
shorter tasks under both conditions (Table~\ref{tab:benchmark-horizons}).
Under OOD resets, none of the five learned policies exceeded 15\% mean
success on the longer tasks. When several methods fail every trial,
success rates alone cannot tell us how far each progressed.}

\FloatBarrier
\Needspace{12\baselineskip}
\subsection[Stage-Level Policy Performance]{\benchrev{Stage-Level Policy Performance}}
\label{sec:benchmark-results}

\benchrev{\textbf{Progress at equal success rates.}
We compared pairs of methods on the same task under the same reset
condition. Of 61 pairs tied on success rate, 48 differed in mean stage
score (Table~\ref{tab:benchmark-score-ties}). Even when both methods
failed all 20 trials, their stage scores differed in 33 of 40 comparisons.}

\benchrev{\textbf{Where policies fall short.}
In basket packing, the robot must load an apple and a can into a basket,
carry it to a counter and set it down. In the two trials shown in
Figure~\ref{fig:qualitative-policies}(a), \ourPolicy and \(\pi_{0.5}\)
started from the same initial state and both loaded the two items.
Only \ourPolicy carried the basket to the counter and set it down.}

\benchrev{Figure~\ref{fig:qualitative-policies}(b) shows how stage records
distinguish two methods with zero success in all 20 ID trials.
WB-WAM earned credit for loading the apple in 11 trials but never for
loading the can. \mbox{GR00T N1.7} earned credit for both items in three
trials but never for carrying the loaded basket.}

\begin{figure}[H]
  \centering
  \includegraphics[width=\linewidth]{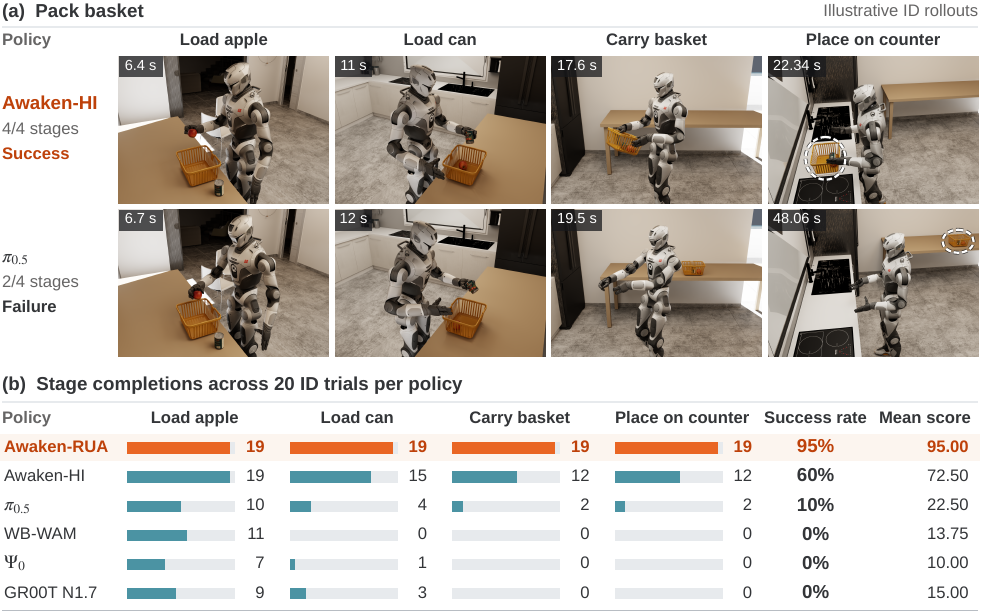}
  \caption[Stage completion in basket packing]{\benchrev{\textbf{Stage completion in basket packing.}
    \textbf{(a)} Two illustrative rollouts from the same initial state.
    \textbf{(b)} Stage completion counts, success rate and mean stage score
    across 20 ID trials per method.}}
  \label{fig:qualitative-policies}
\end{figure}

\begin{table}[H]
  \centering
  \caption[Conditional stage completion by action family]{\textbf{Conditional stage completion by action family.}
    The last column pools eligible stage attempts across methods.
    \textbf{Bold} and \underline{underlining} mark first and second in each row.
    \textit{Italic} entries (fewer than 20 eligible attempts) count toward pooled rates but are unranked.}
  \label{tab:benchmark-action-rates}
  \begingroup\small
\setlength{\tabcolsep}{2pt}
\renewcommand{\arraystretch}{1.04}
\begin{tabular*}{\linewidth}{@{\extracolsep{\fill}}l*{8}{c}@{}}
\toprule
\multirow{2}{*}{\textbf{Action family}} & \multirow{2}{*}{\textbf{Split}} & \multicolumn{6}{c}{\textbf{Conditional stage completion (\%)}} & \textbf{All methods} \\
\cmidrule(lr){3-8}\cmidrule(l){9-9}
 & & \policyheading{Awaken-RUA} & \policyheading{Awaken-HI} & \policyheading{WB-WAM} & \policyheading{\(\pi_{0.5}\)} & \policyheading{\(\Psi_0\)} & \policyheading{GR00T N1.7} & \footnotesize ID $-$ OOD (pp) \\
\midrule
\multirow{2}{*}{Place \& release} & ID & \underline{85.5} & \textbf{90.7} & 71.9 & 73.0 & 46.3 & 53.2 & \multirow{2}{*}{\(+23.4\)} \\
 & OOD & \textbf{73.0} & \underline{63.0} & 47.9 & 46.2 & 25.9 & 13.3 &  \\
\addlinespace[3pt]
\multirow{2}{*}{Hand setup \& grasp} & ID & \textbf{97.0} & \underline{84.8} & 76.3 & 75.2 & 71.3 & 64.4 & \multirow{2}{*}{\(+22.0\)} \\
 & OOD & \textbf{80.8} & \underline{64.0} & 51.0 & 51.0 & 48.9 & 42.3 &  \\
\addlinespace[3pt]
\multirow{2}{*}{Pick up \& lift} & ID & \textbf{95.4} & \underline{68.3} & 62.5 & 55.4 & 39.4 & 26.1 & \multirow{2}{*}{\(+19.2\)} \\
 & OOD & \textbf{74.5} & \underline{49.7} & 31.1 & 36.0 & 23.1 & 17.0 &  \\
\addlinespace[3pt]
\multirow{2}{*}{Push \& press} & ID & \textbf{98.8} & 71.4 & \underline{75.4} & 63.2 & 61.7 & 72.4 & \multirow{2}{*}{\(+3.5\)} \\
 & OOD & \textbf{87.5} & 65.2 & \underline{80.0} & 78.4 & 55.8 & 57.7 &  \\
\addlinespace[3pt]
\multirow{2}{*}{Open \& close} & ID & \textbf{99.2} & \underline{81.2} & 70.7 & 81.1 & 53.8 & 59.6 & \multirow{2}{*}{\(+2.1\)} \\
 & OOD & \textbf{91.3} & \underline{80.9} & 66.7 & 77.5 & 56.7 & 58.9 &  \\
\addlinespace[3pt]
\multirow{2}{*}{Approach \& align} & ID & \textbf{100} & 97.7 & \underline{99.5} & 97.3 & 90.5 & 92.8 & \multirow{2}{*}{\(+1.3\)} \\
 & OOD & \underline{97.6} & 97.3 & \textbf{97.7} & 93.7 & 90.9 & 93.2 &  \\
\addlinespace[3pt]
\multirow{2}{*}{Carry \& turn} & ID & \underline{98.0} & 95.3 & \textbf{100} & 94.1 & \textit{89.5} & 81.0 & \multirow{2}{*}{\(+1.2\)} \\
 & OOD & 91.1 & \textbf{97.2} & \textit{93.3} & \underline{95.0} & \textit{100} & \textit{100} &  \\
\addlinespace[3pt]
\multirow{2}{*}{Posture reset} & ID & \textbf{97.7} & 94.9 & \underline{96.8} & 64.0 & \textit{77.8} & \textit{46.7} & \multirow{2}{*}{\(-2.8\)} \\
 & OOD & \textbf{93.5} & \underline{91.3} & \textit{90.0} & \textit{75.0} & \textit{100} & \textit{50.0} &  \\
\bottomrule
\end{tabular*}
\endgroup

\end{table}

\Needspace{7\baselineskip}
\benchrev{\textbf{Performance across action families.}
We compare each action across trials in which all preceding stages
retained credit at termination (Table~\ref{tab:benchmark-action-counts}).
Across the six methods, ID completion rates ranged from 90.5\% to 100\%
for approach and alignment, but from 26.1\% to 95.4\% for pickup and lifting
(Table~\ref{tab:benchmark-action-rates}). Pooling eligible stages across
methods, the largest drops from ID to OOD occurred in placement and release
(23.4 percentage points) and hand setup and grasp adjustment (22.0 percentage points).
For approach and alignment, the drop was 1.3 percentage points.}
\endgroup
\FloatBarrier

\section{Real-to-Sim Validation}
\label{sec:real2sim}

\begin{revblock}
Can simulation reproduce the performance differences observed on the real robot?
We calibrate the simulator against real measurements, then freeze its configuration
for a separate evaluation of two policies deployed on the T800 Pro.
\end{revblock}

\subsection{Real-to-Sim Alignment}
\label{sec:real2sim-factors}

\begin{revblock}
A grasp can fail because the policy misjudges an object's position or
because the fingers close too late. To distinguish these errors, we
examine action prediction and execution separately.

\textbf{Scene and control alignment.}
We register the scene using LiDAR scans and stereo images and model objects
from measured dimensions and masses. Matching robot limb silhouettes to
recorded images gives the camera pose and the time offset between images
and joint measurements. We use the robot's action decoder, whole-body
controller and control timing.

\textbf{Observation replay.}
We render the robot's view using 3D Gaussian splatting for the background
and physically based materials for interactive objects. We replace each
recorded image with its rendered counterpart and compare predicted wrist
trajectories, keeping the policy, robot state and instruction fixed.

\textbf{Command replay.}
With recorded commands and joint states, we check whether the controller
reproduces the logged motor targets. Replaying the same commands with
simulated feedback reveals tracking errors. We estimate actuator delays
from joint and torque measurements and test contact during walking and grasping.

\textbf{Closed-loop validation.}
In tabletop sorting, a less accurate camera pose brought simulated success
closer to the real result even as the object's projection error increased.
We therefore use physical measurements and replay diagnostics to guide
calibration. Appendix~\ref{app:visual-configurations} details the procedure,
from replay tests to stage-level comparisons across three tasks
(Appendix~\ref{app:stage-sensitivity}).
\end{revblock}

\Needspace{5\baselineskip}
\subsection{Zero-Shot Real-to-Sim Evaluation}
\label{sec:outcomes}
\label{sec:real2sim-evaluation}

\begin{figure}[!ht]
  \centering
  \includegraphics[width=\textwidth]{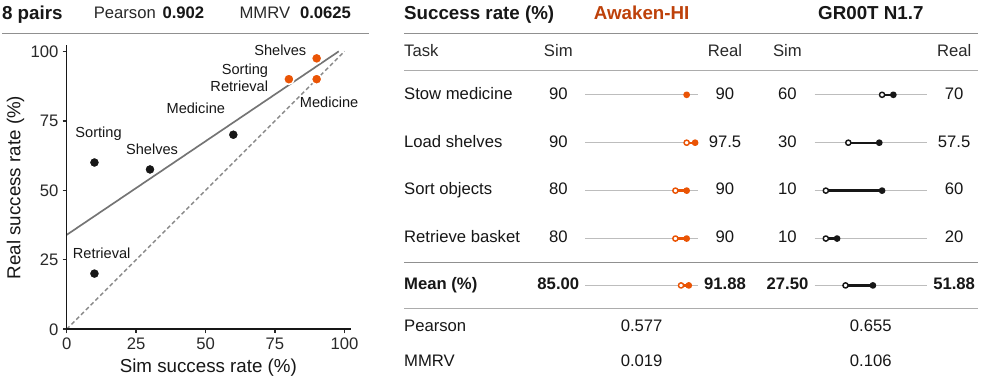}
  \caption{\rev{\textbf{Zero-shot real-to-sim evaluation on four tasks.}
    On the left, the dashed line marks equality and the solid line fits all eight pairs.
    Sorting and basket retrieval coincide for \ourPolicy.
    On the right, open and filled circles show simulated and real scores.
    The right panel reports both metrics separately for each policy across
    four tasks. Shelf loading averages four stage ranges.}}
  \label{fig:real2sim-agreement}
\end{figure}

\begin{revblock}
\textbf{Evaluation protocol.}
We ran \ourPolicy and \mbox{GR00T N1.7} in simulation with their
real-world deployment weights unchanged and the same success criteria
as on the robot. We held \mbox{GR00T N1.7} out of calibration. These
280 trials are separate from the leaderboard in Section~\ref{sec:experiments}.

We compare whole-task success rates for medicine storage, object sorting and basket retrieval. For shelf loading, we average the success rates of four separately evaluated stage ranges (Appendix~\ref{app:zero-shot}). Each task contributes one real--sim pair per policy, giving all four tasks equal weight (Figure~\ref{fig:real2sim-agreement}).
\end{revblock}

\begin{revblock}
\textbf{Policy rankings.}
\ourPolicy outperformed \mbox{GR00T N1.7} on all four tasks in both
environments. Across the eight policy--task pairs, real and simulated
scores had a Pearson correlation of \textbf{0.902} and a mean maximum
rank violation (MMRV) of \textbf{0.0625}~\cite{li2025simpler}.
Only comparisons across different tasks contributed to the nonzero MMRV.
\end{revblock}
\FloatBarrier
\begin{revblock}
\textbf{Absolute performance differences.}
Simulation underestimated success in seven of eight comparisons.
The largest gap was in object sorting. \mbox{GR00T N1.7} succeeded in
six of ten trials on the robot and one of ten in simulation.
Thus, agreement in policy order did not imply accurate estimates of
real-world success. Appendix~\ref{app:zero-shot} reports the task scores
and sensitivity to weighting.
\end{revblock}
\FloatBarrier

\section{Discussion, Limitations, and Conclusion}
\label{sec:discussion}

\red{\textbf{What stage scores reveal.}
When policies tie on task success, their mean stage scores indicate how
far they progressed. The individual stage records then show which
skills need attention. In basket packing, for example, they distinguish
difficulty loading the basket from difficulty carrying it.}

\red{\textbf{Generalization across initial conditions.}
Under shifted starts, completion rates fell more for grasp adjustment
and placement than for approach and alignment.
This suggests that even after reaching the target, policies struggle to
adapt hand movements to changes in the relative positions of the robot
and object.}

\red{\textbf{Limitations.}
The benchmark supplies the current stage instruction based on task progress.
The leaderboard therefore leaves open how well policies can decompose an
overall goal and decide when to switch subtasks on their own.
Our generalization tests mainly vary the starting positions of the robot
and objects. Generalization to new objects, environments and robot embodiments
remains to be evaluated. The real-to-sim comparison covers two policies
and four tasks. The same policy led on every task. It remains unclear
whether simulation can distinguish policies with similar success rates
or reproduce changes in their ranking across tasks.}

\red{\textbf{Conclusion.}
We introduced \ourBench, a benchmark for long-horizon whole-body
loco-manipulation with humanoid robots. It combines continuous execution, stage-level scoring and
real-to-sim validation. The shared evaluation environment and teleoperated
demonstrations support studies of how humanoids coordinate movement and
manipulation over extended tasks.}

\clearpage
\setcitestyle{numbers}

\renewcommand{\bibfont}{\linespread{1.05}\small\interlinepenalty=10000\relax}
\setlength{\bibsep}{3.5pt plus 1pt minus 1pt}
\bibliographystyle{plainnat}
\bibliography{refs}

\clearpage
\appendix
\begingroup
\setlength{\intextsep}{7pt plus 1pt minus 1pt}
\captionsetup{skip=5pt}
\setstretch{1.02}
\section{Stage Completion Criteria}
\label{app:task-catalog}
\label{app:stage-criteria}

Table~\ref{tab:stage-criteria} lists the 62 stages in the order shown in
Figure~\ref{fig:stage-sequences}. Only numbered stages earn credit
in Equation~\ref{eq:stage-score}.

\begingroup
\setlength{\tabcolsep}{3.5pt}
\renewcommand{\arraystretch}{1.04}
\newcommand{\stageHeader}{%
  \toprule
  \textbf{Task} & \textbf{Stage} & \textbf{Conditions for credit} & \textbf{Hold} \\
  \midrule}
\newcommand{\stageNote}[1]{%
  \addlinespace[1.5pt]
  \multicolumn{4}{@{}p{\linewidth}@{}}{\fontsize{8}{9.5}\selectfont\itshape #1}\\}
\newcommand{\taskBreak}{\specialrule{0.25pt}{2pt}{2pt}}

\begin{table}[H]
\centering
\caption[Stage completion criteria for all 18 tasks]{\textbf{Stage completion criteria in reconstructed workspaces.}
Hold times use seconds or 50\,Hz control steps. A dash means no separate hold time.}
\label{tab:stage-criteria}
\fontsize{9}{10}\selectfont
\begin{tabularx}{\linewidth}{@{}p{61pt} p{60pt} >{\raggedright\arraybackslash}X >{\raggedleft\arraybackslash}p{31pt}@{}}
\stageHeader
\textbf{Load shelves} & S1\enspace Approach & Stand near the cart, facing it with low base speed and rotation. & 0.50 \\
 & S2\enspace Lift & Raise the black part's center of mass by over 8\,cm. For 0.30\,s of the lift, the hand must touch the part and the cart must be parked. & 3.00 \\
 & S3\enspace Place & A middle tray supports the released black part as it settles with its center of mass over the tray. & 0.50 \\
 & S4\enspace Return & Stand facing the parked cart at the white pickup point. The white part is untouched in the cart and the black part stays released and stable on its tray. & 0.50 \\
 & S5\enspace Lift & Raise the white part's center of mass by over 8\,cm with hand contact and the cart parked. & 0.30 \\
 & S6\enspace Place & Apply the same placement checks as in S3 to the white part on an upper tray. & 0.50 \\
 & S7\enspace Return & Stand near and face the parked cart. Both parts stay released and stable on their trays. & 0.50 \\
\stageNote{If a placement check fails on return, S4 or S7 remains incomplete. The earlier placement still counts.}

\taskBreak
\textbf{Sort objects} & S1\enspace Approach & Reach the area in front of the wall table with both hands at or above 0.713\,m. & 0.50 \\
 & S2\enspace Lift mug & The bottom of the mug is above 0.645\,m and the left hand is closed. & 0.30 \\
 & S3\enspace Lift car & Maintain S2 with the car bottom above 0.645\,m and the right hand closed. & 0.30 \\
 & S4\enspace Turn & Reach the carry heading with both objects raised and both hands closed. & 0.20 \\
 & S5\enspace Place & Both objects are in their assigned baskets and neither hand is closed. & 0.75 \\
 & S6\enspace Reorient & Turn back through the prescribed arc and face the wall table with S5 satisfied. & 0.20 \\
\stageNote{If either object leaves its assigned basket between S5 and S6, the trial ends in failure.}

\taskBreak
\textbf{Place cup} & S1\enspace Approach & Stand upright within 0.90\,m of the desk edge. & --- \\
 & S2\enspace Lift & Near the desk, lift the cup off the tabletop and clear of the pad while maintaining right-hand contact only. & --- \\
 & S3\enspace Place & The cup meets the position and tilt limits and the pad supports it. & --- \\
 & S4\enspace Release & The cup rests on the pad. Hand loads are low. The right hand opens or clears the cup. & 0.30 \\
\stageNote{Losing the required cup pose before release revokes S3. Placement can be retried.}

\taskBreak
\textbf{Stow medicine} & S1\enspace Approach & Enter the shelf approach area with low base speed and rotation. & 0.30 \\
 & S2\enspace Place & The box settles with its center of mass inside the bin and both hands clear. & --- \\
 & S3\enspace Stand & Stand upright with both arms lowered while the placement checks still pass. & --- \\
\stageNote{If the box center of mass leaves the bin before S3 is complete, S2 is revoked and can be retried.}

\taskBreak
\textbf{Discard bottle} & S1\enspace Lift & The bottle center of mass rises more than 8\,cm above its initial height. & 0.30 \\
 & S2\enspace Turn & Hold the bottle and turn to the target heading away from the shelf. & --- \\
 & S3\enspace Carry & Hold the bottle near the bin approach point and face the bin. & --- \\
 & S4\enspace Pedal down & Stay near the bin with the bottle held outside it. The right foot loads the pedal. Pedal and lid angles reach at least 8\textdegree{} and 50\textdegree{}, respectively. & --- \\
 & S5\enspace Drop & The bottle center of mass is inside the bin and both hands are clear. & --- \\
 & S6\enspace Pedal up & Pedal angle falls to 2\textdegree{} or less. The bottle center of mass stays inside the bin. & 1.00 \\
\stageNote{S5 does not require continuous pedal pressure. S6 has no standing posture check.}

\taskBreak
\textbf{Retrieve basket} & S1\enspace Align & Enter the approach ellipse in a safe stance and face the target. & 12\,steps \\
 & S2\enspace Open & Slide the door to the required opening while maintaining a safe stance. & 13\,steps \\
 & S3\enspace Lift & Keep the door clear and lift the basket at least 20\,cm above the shelf. The right wrist tracks one handle. Fingers curl on at least 12 of 15\,steps, including the last. & 15\,steps \\
 & S4\enspace Both hands & Keep the basket raised with both hands in contact. Each hand tracks a different handle for 25\,steps with bilateral fingertip contact on at least 20, including the last. & 50\,steps \\
 & S5\enspace Place & The basket rests upright on the floor in the target area with limited drift. Both hands remain disengaged for 12\,steps. & 30\,steps \\
\stageNote{A drop back to shelf height before S4 is complete revokes S3 only. The robot may retry the lift.}
\bottomrule
\end{tabularx}
\end{table}

\clearpage
\begin{table}[H]
\ContinuedFloat
\centering
\caption[]{\textbf{Stage completion criteria in hand-built environments} (continued).
Hold times are in seconds. A dash indicates no separate hold time.}
\fontsize{9}{10}\selectfont
\begin{tabularx}{\linewidth}{@{}p{61pt} p{60pt} >{\raggedright\arraybackslash}X >{\raggedleft\arraybackslash}p{31pt}@{}}
\stageHeader
\textbf{Open oven} & S1\enspace Approach & Stand upright near and facing the oven. The upper door stays closed and the left hand does not load either door. & 0.20 \\
 & S2\enspace Grasp & Load the lower handle with the right hand while maintaining posture and the door constraints in S1. & 0.10 \\
 & S3\enspace Open & A right-hand pull is detected and the lower door stays open beyond 30\textdegree{}. & 1.00 \\

\taskBreak
\textbf{Pass drill} & S1\enspace Approach & Face the drill at a distance of 0.25--0.75\,m and a heading error below 45\textdegree{}. & 0.20 \\
 & S2\enspace Lift & The right hand holds the drill with its base over 3\,cm above the table. & 0.50 \\
 & S3\enspace Handover & Only the left hand holds the drill, still over 3\,cm above the table. & 0.50 \\
 & S4\enspace Carry & Hold the drill in the left hand only and face the basket at the distance and heading specified in S1. & 0.50 \\
 & S5\enspace Place & Release the drill inside the basket. Both the drill and the basket settle. & 1.00 \\
\stageNote{The trial fails if base height, uprightness or drill height falls outside its safety limits.}

\taskBreak
\textbf{Pack basket} & S1\enspace Load apple & The right hand helps place the apple. It rests supported in the basket with low hand load and little relative motion. & 0.25 \\
 & S2\enspace Load can & The left hand helps place the can under the same checks. The apple stays in the basket with low hand load. & 0.25 \\
 & S3\enspace Carry & Carry the loaded basket upright with both hands to within 0.85\,m of the counter, or satisfy the placement checks in S4. & 0.15 \\
 & S4\enspace Place & The counter supports the released, upright basket. The basket and both items settle with both items inside. & 0.40 \\
\stageNote{Before S3, both hands must lift the loaded basket at least 4\,cm for 0.10\,s. This adds no stage credit.}

\taskBreak
\textbf{Carry box} & S1\enspace Approach & Base center of mass and box origin are within 0.75\,m in the horizontal plane. & --- \\
 & S2\enspace Lift & The bottom of the box rises from near the floor to a height above 10\,cm. & --- \\
 & S3\enspace Place & The box settles on the table with its origin over the tabletop and its bottom within 1.5\,cm of the surface. & 1.00 \\

\taskBreak
\textbf{Push chair} & S1\enspace Push & The seat is in the target region, the chair is upright and both seat and base have low linear and angular speeds. & 0.20 \\

\taskBreak
\textbf{Pick up drill} & S1\enspace Approach & Pass both checkpoints on one side of the shelf and reach the table area. & --- \\
 & S2\enspace Grasp & At the source table, the right thumb and either index or middle finger exert force on the drill. & --- \\
 & S3\enspace Lift & Hold the drill at least 20\,cm above its nominal height with the S2 grip. & 0.50 \\
\stageNote{The trial fails if any left-hand link exerts more than 0.10\,N on the drill at any time.}

\taskBreak
\textbf{Lift box} & S1\enspace Grasp & Both hands exert force on the box at its source table. & --- \\
 & S2\enspace Lift & Both hands stay in contact with the box held at least 20\,cm above its nominal starting height. & 0.50 \\

\taskBreak
\textbf{Open bin} & S1\enspace Approach & Stand upright near and facing the bin with a valid lid angle reading. & --- \\
 & S2\enspace Open & The lid crosses from below 60\textdegree{} to at least 60\textdegree{} and stays open. & 0.30 \\

\taskBreak
\textbf{Open fridge} & S1\enspace Approach & The base enters the approach region with a valid right door angle reading. & --- \\
 & S2\enspace Open & The right door remains open beyond 75\textdegree{}. & 1.00 \\

\taskBreak
\textbf{Open door} & S1\enspace Press & The left hand depresses the handle and the latch retracts at least 18\,mm. & --- \\
 & S2\enspace Open & A left-hand push is detected and the door stays open at least 45\textdegree{}. & 0.50 \\

\taskBreak
\textbf{Close door} & S1\enspace Grasp & The left hand contacts the handle while the door is open beyond 3\textdegree{}. & --- \\
 & S2\enspace Close & After at least 5\textdegree{} of closing travel under left-hand contact, the angle stays between \textminus{}10\textdegree{} and 3\textdegree{} and hinge speed is at most 0.1\,rad/s. & 0.50 \\

\taskBreak
\textbf{Press button} & S1\enspace Reach & The extended right index finger is within 8\,cm of the button, thumb and middle finger curled, with button depth below 10\,mm. & --- \\
 & S2\enspace Press & Button depth is 10--17\,mm with at least 0.1\,mm of travel attributed to the right index finger. & --- \\
\bottomrule
\end{tabularx}
\end{table}
\endgroup

\clearpage

\section[Experimental Settings and Detailed Results]{\benchrev{Experimental Settings and Detailed Results}}
\label{app:benchmark-results}
\begingroup
\setlength{\parskip}{3pt plus 1pt minus 1pt}
\setlength{\intextsep}{4pt plus 1pt minus 1pt}
\captionsetup{skip=4pt}
\subsection{Training and Evaluation Settings}
\label{app:task-results}

\textbf{Training data.}
All five learned policies used the same demonstrations across all 18 tasks.
We excluded five of the 1,620 training trajectories because of abrupt
changes in base position, abnormal initial yaw rates or inconsistent pose
records. The remaining 1,615 demonstrations contained 868,902 frames at
30\,Hz. We used no additional demonstrations. The 180 held-out
demonstrations played no role in training or checkpoint selection.

\textbf{Fine-tuning.}
We trained each model for 40,000 updates with AdamW, a global batch size
of 32 and random seed 42. Learning rates peaked at the end of warmup
and then followed a cosine decay schedule (Table~\ref{tab:policy-training}).
For each model, ID and OOD trials used the same final checkpoint and
normalization statistics.

\begin{table}[H]
  \centering\small
  \setstretch{1.08}
  \caption{\textbf{Fine-tuning settings for the five learned policies.}
    All runs used PPU-ZW810E accelerators. Each trainer reports elapsed
    training time, excluding queueing and evaluation.}
  \label{tab:policy-training}
  \begingroup
\setlength{\tabcolsep}{5pt}
\renewcommand{\arraystretch}{1.25}
\begin{tabularx}{\linewidth}{@{}l>{\raggedright\arraybackslash}p{0.30\linewidth}>{\raggedright\arraybackslash}X@{}}
  \toprule
  \textbf{Policy} & \textbf{Initial checkpoint} & \textbf{Parameters updated} \\
  \midrule
  \ourPolicy & Awaken-HI & All parameters, with a lower learning rate for the vision-language backbone. \\
  \addlinespace[3pt]
  WB-WAM & WB-WAM-Pretrain-Midtrain, step~37,617 & Video expert, action expert and state encoder. \\
  \addlinespace[3pt]
  \(\pi_{0.5}\) & \texttt{lerobot/pi05\_base} & All parameters. We retained the pretrained action expert and reinitialized its input and output projections. \\
  \addlinespace[3pt]
  \(\Psi_0\) & USC-PSI-Lab/psi-model, \(\Psi_0\) SONIC & Adapted action head initialized with compatible weights from 12 Transformer blocks. The vision-language backbone remained frozen. \\
  \addlinespace[3pt]
  GR00T N1.7 & \texttt{nvidia/GR00T-N1.7-3B} & Projection layers, diffusion model and vision-language feature layers in the action head. The backbone remained frozen. \\
  \midrule
\end{tabularx}\par
\begin{tabular*}{\linewidth}{@{}l@{\hspace{10pt}\extracolsep{\fill}}lrrrr@{}}
  \textbf{Policy} & \textbf{Peak learning rate} & \textbf{Warmup steps} &
  \textbf{PPUs} & \textbf{Batch per PPU} & \textbf{Time (h:mm:ss)} \\
  \midrule
  \ourPolicy & \(10^{-5}\) backbone, \(10^{-4}\) otherwise & 2,000 & 8 & 4 & 4:06:31 \\
  WB-WAM & \(10^{-4}\) & 1,000 & 32 & 1 & 6:53:05 \\
  \(\pi_{0.5}\) & \(10^{-4}\) & 1,000 & 32 & 1 & 7:43:41 \\
  \(\Psi_0\) & \(10^{-4}\) & 1,000 & 32 & 1 & 2:12:10 \\
  GR00T N1.7 & \(10^{-4}\) & 2,000 & 32 & 1 & 2:20:09 \\
  \bottomrule
\end{tabular*}
\endgroup

\end{table}

\textbf{Controller development.}
For \mbox{Awaken-RUA}, a language model wrote a Python controller for
each task using 128 exploration episodes and no demonstrations. We used
the same frozen controller for ID and OOD trials on held-out seeds.
During evaluation, the controller used the same observation and action
interfaces and stage instructions as the learned policies, with no
language model calls. The exploration episodes are excluded from the
4,320 leaderboard trials.

\textbf{Initial conditions.}
We match the initial state across all six methods for each of the 20 trials per task and condition.
Shelf loading uses a fixed ID start. We accept an OOD start only if it remains
stable for 100 control steps without completing a stage.
Table~\ref{tab:task-times} lists the time limit for each task.

\clearpage
\subsection{Per-Task Results}
\label{app:horizons}

\begin{table}[H]
  \centering
  \setstretch{1.06}
  \caption[Per-task performance under stage guidance]{\textbf{Per-task performance under stage guidance.}
    We group tasks by median demonstration duration (short $<10$\,s, long $\geq 10$\,s).
    For SR (\%) and SS, \textbf{bold} marks the highest value in each row and
    \underline{underlining} the next distinct value.}
  \label{tab:benchmark-per-task}
  \begingroup\small
\setlength{\tabcolsep}{1pt}
\renewcommand{\arraystretch}{1.00}
\begin{tabular*}{\linewidth}{@{\extracolsep{\fill}}lcc*{6}{rr}@{}}
\toprule
\multicolumn{3}{@{}l}{\textbf{Evaluation setting}} & \multicolumn{2}{c}{\policyheading{Awaken-RUA}} & \multicolumn{2}{c}{\policyheading{Awaken-HI}} & \multicolumn{2}{c}{\policyheading{WB-WAM}} & \multicolumn{2}{c}{\policyheading{\(\pi_{0.5}\)}} & \multicolumn{2}{c}{\policyheading{\(\Psi_0\)}} & \multicolumn{2}{c}{\policyheading{GR00T N1.7}} \\
\cmidrule(lr){4-5}\cmidrule(lr){6-7}\cmidrule(lr){8-9}\cmidrule(lr){10-11}\cmidrule(lr){12-13}\cmidrule(lr){14-15}
\textbf{Task} & \textbf{Stages} & \textbf{Split} & \textbf{SR} & \textbf{SS} & \textbf{SR} & \textbf{SS} & \textbf{SR} & \textbf{SS} & \textbf{SR} & \textbf{SS} & \textbf{SR} & \textbf{SS} & \textbf{SR} & \textbf{SS} \\
\midrule
\multicolumn{15}{@{}l}{\textbf{Short-horizon tasks (11)}} \\
\multirow{2}{*}{Carry box} & \multirow{2}{*}{3} & ID & \textbf{100} & \textbf{100.00} & \textbf{100} & \textbf{100.00} & \underline{95} & \underline{98.33} & 90 & 95.00 & 75 & 85.00 & 0 & 35.00 \\
 &  & OOD & \underline{95} & \underline{98.33} & \textbf{100} & \textbf{100.00} & \underline{95} & 96.67 & 80 & 88.33 & 55 & 75.00 & 5 & 38.33 \\
\noalign{\vskip.9pt\hrule height .2pt\vskip.9pt}
\multirow{2}{*}{Open bin} & \multirow{2}{*}{2} & ID & \textbf{100} & \textbf{100.00} & 80 & 90.00 & 85 & 92.50 & \underline{95} & \underline{97.50} & 35 & 67.50 & 70 & 85.00 \\
 &  & OOD & \textbf{100} & \textbf{100.00} & 90 & 95.00 & 75 & 87.50 & \underline{95} & \underline{97.50} & 40 & 70.00 & 55 & 77.50 \\
\noalign{\vskip.9pt\hrule height .2pt\vskip.9pt}
\multirow{2}{*}{Push chair} & \multirow{2}{*}{1} & ID & \textbf{100} & \textbf{100.00} & 65 & 65.00 & 90 & 90.00 & \underline{95} & \underline{95.00} & 65 & 65.00 & 80 & 80.00 \\
 &  & OOD & \textbf{95} & \textbf{95.00} & 65 & 65.00 & \underline{85} & \underline{85.00} & \textbf{95} & \textbf{95.00} & 70 & 70.00 & 70 & 70.00 \\
\noalign{\vskip.9pt\hrule height .2pt\vskip.9pt}
\multirow{2}{*}{Open oven} & \multirow{2}{*}{3} & ID & \textbf{100} & \textbf{100.00} & \underline{90} & \underline{95.00} & \textbf{100} & \textbf{100.00} & 60 & 81.67 & 85 & 91.67 & 55 & 75.00 \\
 &  & OOD & \textbf{100} & \textbf{100.00} & 65 & 80.00 & \underline{95} & \underline{96.67} & 75 & 86.67 & 85 & 93.33 & 50 & 68.33 \\
\noalign{\vskip.9pt\hrule height .2pt\vskip.9pt}
\multirow{2}{*}{Close door} & \multirow{2}{*}{2} & ID & \textbf{95} & \textbf{97.50} & 85 & 92.50 & 65 & 80.00 & \underline{90} & \underline{95.00} & 45 & 60.00 & 55 & 65.00 \\
 &  & OOD & \underline{55} & \underline{72.50} & \textbf{75} & \textbf{77.50} & 45 & 55.00 & 50 & 57.50 & 40 & 45.00 & 35 & 45.00 \\
\noalign{\vskip.9pt\hrule height .2pt\vskip.9pt}
\multirow{2}{*}{Open door} & \multirow{2}{*}{2} & ID & \textbf{100} & \textbf{100.00} & 50 & 70.00 & \underline{75} & \underline{80.00} & 45 & 60.00 & 10 & 40.00 & 30 & 57.50 \\
 &  & OOD & \textbf{75} & \textbf{80.00} & \underline{65} & \textbf{80.00} & \underline{65} & \underline{72.50} & 45 & 60.00 & 15 & 30.00 & 25 & 45.00 \\
\noalign{\vskip.9pt\hrule height .2pt\vskip.9pt}
\multirow{2}{*}{Press button} & \multirow{2}{*}{2} & ID & \textbf{95} & \textbf{97.50} & \underline{50} & \underline{72.50} & 10 & 32.50 & 15 & 45.00 & 5 & 15.00 & 30 & 52.50 \\
 &  & OOD & \textbf{55} & \textbf{65.00} & \underline{25} & \underline{52.50} & 5 & 12.50 & 10 & 17.50 & 5 & 7.50 & 15 & 35.00 \\
\noalign{\vskip.9pt\hrule height .2pt\vskip.9pt}
\multirow{2}{*}{Pick up drill} & \multirow{2}{*}{3} & ID & \textbf{85} & \textbf{90.00} & \underline{40} & \underline{55.00} & 25 & \underline{55.00} & 20 & 41.67 & 0 & 5.00 & 30 & 50.00 \\
 &  & OOD & \textbf{55} & \textbf{73.33} & \underline{15} & 35.00 & 5 & 36.67 & 10 & 21.67 & 0 & 3.33 & \underline{15} & \underline{40.00} \\
\noalign{\vskip.9pt\hrule height .2pt\vskip.9pt}
\multirow{2}{*}{Lift box} & \multirow{2}{*}{2} & ID & \textbf{100} & \textbf{100.00} & 75 & 77.50 & \underline{85} & \underline{85.00} & 65 & 65.00 & 80 & \underline{85.00} & 5 & 22.50 \\
 &  & OOD & \textbf{75} & \textbf{75.00} & 35 & 40.00 & 35 & \underline{47.50} & 30 & 35.00 & \underline{40} & 45.00 & 0 & 15.00 \\
\noalign{\vskip.9pt\hrule height .2pt\vskip.9pt}
\multirow{2}{*}{Open fridge} & \multirow{2}{*}{2} & ID & \textbf{100} & \textbf{100.00} & 75 & 87.50 & \underline{85} & \underline{92.50} & 75 & 87.50 & 55 & 77.50 & 40 & 70.00 \\
 &  & OOD & \textbf{95} & \textbf{97.50} & 70 & 85.00 & \underline{80} & \underline{90.00} & 50 & 72.50 & 30 & 65.00 & 40 & 65.00 \\
\noalign{\vskip.9pt\hrule height .2pt\vskip.9pt}
\multirow{2}{*}{Stow medicine} & \multirow{2}{*}{3} & ID & 20 & 48.33 & \underline{75} & \underline{83.33} & \textbf{80} & \textbf{86.67} & 45 & 73.33 & 30 & 53.33 & 0 & 30.00 \\
 &  & OOD & 10 & 35.00 & \textbf{60} & \textbf{75.00} & 20 & 46.67 & \underline{30} & \underline{56.67} & 5 & 35.00 & 0 & 21.67 \\
\midrule
\multicolumn{15}{@{}l}{\textbf{Long-horizon tasks (7)}} \\
\multirow{2}{*}{Pack basket} & \multirow{2}{*}{4} & ID & \textbf{95} & \textbf{95.00} & \underline{60} & \underline{72.50} & 0 & 13.75 & 10 & 22.50 & 0 & 10.00 & 0 & 15.00 \\
 &  & OOD & \textbf{15} & \textbf{33.75} & \underline{0} & 1.25 & \underline{0} & 0.00 & \underline{0} & \underline{3.75} & \underline{0} & 0.00 & \underline{0} & 0.00 \\
\noalign{\vskip.9pt\hrule height .2pt\vskip.9pt}
\multirow{2}{*}{Pass drill} & \multirow{2}{*}{5} & ID & \underline{65} & \textbf{90.00} & \underline{65} & 74.00 & \textbf{70} & \underline{82.00} & \underline{65} & 77.00 & 25 & 56.00 & 5 & 34.00 \\
 &  & OOD & 5 & 31.00 & \textbf{35} & \textbf{49.00} & 10 & 25.00 & \underline{20} & \underline{43.00} & 10 & 29.00 & 0 & 24.00 \\
\noalign{\vskip.9pt\hrule height .2pt\vskip.9pt}
\multirow{2}{*}{Load shelves} & \multirow{2}{*}{7} & ID & \textbf{70} & \textbf{87.14} & \underline{5} & 19.29 & 0 & 14.29 & 0 & 16.43 & 0 & 13.57 & 0 & \underline{22.86} \\
 &  & OOD & \textbf{50} & \textbf{71.43} & \underline{5} & 21.43 & 0 & 14.29 & 0 & 20.71 & 0 & 15.71 & 0 & \underline{22.86} \\
\noalign{\vskip.9pt\hrule height .2pt\vskip.9pt}
\multirow{2}{*}{Place cup} & \multirow{2}{*}{4} & ID & \textbf{75} & \textbf{88.75} & \underline{15} & 43.75 & \underline{15} & \underline{55.00} & \underline{15} & 45.00 & 0 & 33.75 & 0 & 25.00 \\
 &  & OOD & \textbf{5} & \textbf{32.50} & \underline{0} & \textbf{32.50} & \textbf{5} & \underline{31.25} & \underline{0} & 25.00 & \underline{0} & 25.00 & \underline{0} & 25.00 \\
\noalign{\vskip.9pt\hrule height .2pt\vskip.9pt}
\multirow{2}{*}{Sort objects} & \multirow{2}{*}{6} & ID & \textbf{90} & \textbf{95.83} & \underline{70} & \underline{75.83} & 30 & 42.50 & 10 & 40.83 & 0 & 25.83 & 25 & 43.33 \\
 &  & OOD & \textbf{60} & \textbf{71.67} & \underline{10} & \underline{26.67} & 0 & 18.33 & 0 & 22.50 & 0 & 16.67 & 5 & 23.33 \\
\noalign{\vskip.9pt\hrule height .2pt\vskip.9pt}
\multirow{2}{*}{Retrieve basket} & \multirow{2}{*}{5} & ID & \underline{40} & \textbf{76.00} & \textbf{50} & \underline{73.00} & 0 & 20.00 & 0 & 38.00 & 0 & 31.00 & 10 & 38.00 \\
 &  & OOD & \textbf{45} & \textbf{77.00} & \underline{20} & \underline{53.00} & 0 & 20.00 & 0 & 38.00 & 5 & 39.00 & 5 & 35.00 \\
\noalign{\vskip.9pt\hrule height .2pt\vskip.9pt}
\multirow{2}{*}{Discard bottle} & \multirow{2}{*}{6} & ID & \textbf{100} & \textbf{100.00} & \underline{40} & \underline{49.17} & \underline{40} & 45.83 & 25 & 45.83 & 5 & 9.17 & 10 & 15.00 \\
 &  & OOD & \textbf{75} & \textbf{81.67} & \underline{35} & \underline{52.50} & 25 & 30.00 & 15 & 23.33 & 0 & 2.50 & 0 & 2.50 \\
\bottomrule
\end{tabular*}
\endgroup

\end{table}

\clearpage
\setlength{\intextsep}{7pt plus 1pt minus 1pt}
\captionsetup{skip=5pt}
\begin{table}[H]
  \centering
  \setstretch{1.22}
  \caption[Performance by task duration]{\benchrev{\textbf{Performance by task duration.}
    We average tasks equally within each group in Table~\ref{tab:benchmark-per-task}.
    Duration is the median time from first to last frame across 100 demonstrations per task.
    Bold marks column maxima.}}
  \label{tab:benchmark-horizons}
  \begingroup\small
\setlength{\tabcolsep}{2pt}
\renewcommand{\arraystretch}{1.02}
\begin{tabular*}{\linewidth}{@{\extracolsep{\fill}}l*{8}{c}@{}}
\toprule
 & \multicolumn{4}{c}{\textbf{ID}} & \multicolumn{4}{c}{\textbf{OOD}} \\
\cmidrule(lr){2-5}\cmidrule(l){6-9}
 & \multicolumn{2}{c}{Short (11 tasks)} & \multicolumn{2}{c}{Long (7 tasks)} & \multicolumn{2}{c}{Short (11 tasks)} & \multicolumn{2}{c}{Long (7 tasks)} \\
\cmidrule(lr){2-3}\cmidrule(lr){4-5}\cmidrule(lr){6-7}\cmidrule(l){8-9}
\textbf{Policy} & SR (\%) & SS & SR (\%) & SS & SR (\%) & SS & SR (\%) & SS \\
\midrule
Awaken-RUA & \textbf{90.45} & \textbf{93.94} & \textbf{76.43} & \textbf{90.39} & \textbf{73.64} & \textbf{81.06} & \textbf{36.43} & \textbf{57.00} \\
Awaken-HI & 71.36 & 80.76 & 43.57 & 58.22 & 60.45 & 71.36 & 15.00 & 33.76 \\
WB-WAM & 72.27 & 81.14 & 22.14 & 39.05 & 55.00 & 66.06 & 5.71 & 19.84 \\
\(\pi_{0.5}\) & 63.18 & 76.06 & 17.86 & 40.80 & 51.82 & 62.58 & 5.00 & 25.19 \\
\(\Psi_0\) & 44.09 & 58.64 & 4.29 & 25.62 & 35.00 & 49.02 & 2.14 & 18.27 \\
GR00T N1.7 & 35.91 & 56.59 & 7.14 & 27.60 & 28.18 & 47.35 & 1.43 & 18.96 \\
\bottomrule
\end{tabular*}
\endgroup

\end{table}

\textbf{Ranking sensitivity.}\label{app:rank-sensitivity}
We omitted each task in turn and averaged unrounded SS over the remaining
17 tasks. \mbox{Awaken-RUA} ranked first in every case.
Omitting a task reversed the SS ranking of WB-WAM and \(\pi_{0.5}\)
in 8 of 18 cases under OOD and in none under ID.

\subsection{Stage-Level Diagnostics}
\label{app:stage-results}

\begin{table}[H]
  \centering
  \setstretch{1.22}
  \caption[Stage scores at equal success rates]{\benchrev{\textbf{Stage scores at equal success rates.}
    Each task and condition yields 15 pairs. Percentages are relative to ties.
    The last two columns show ties at zero success.}}
  \label{tab:benchmark-score-ties}
  \begingroup\small
\setlength{\tabcolsep}{2pt}
\renewcommand{\arraystretch}{1.00}
\begin{tabular*}{\linewidth}{@{\extracolsep{\fill}}l*{7}{c}@{}}
\toprule
 & & \multicolumn{4}{c}{\textbf{Equal SR}} & \multicolumn{2}{c}{\textbf{Both SR = 0}} \\
\cmidrule(lr){3-6}\cmidrule(l){7-8}
\textbf{Setting} & Pairs & Ties & Different SS & Median $|\Delta\mathrm{SS}|$ & $|\Delta\mathrm{SS}|\geq 10$ & Ties & Different SS \\
\midrule
ID & 270 & 24 & 20 (83.3\%) & 4.38 & 6 & 13 & 13 \\
OOD & 270 & 37 & 28 (75.7\%) & 3.75 & 1 & 27 & 20 \\
\midrule
All & 540 & 61 & 48 (78.7\%) & 3.75 & 7 & 40 & 33 \\
\bottomrule
\end{tabular*}
\endgroup

\end{table}

\begin{table}[H]
  \centering
  \setstretch{1.22}
  \caption[Stage counts by action family]{\benchrev{\textbf{Stage counts by action family.}
    Entries show credited / eligible stages for Table~\ref{tab:benchmark-action-rates}.
    We count each stage at most once per trial. The first stage always qualifies.
    Later stages qualify if all preceding stages retain credit at termination.}}
  \label{tab:benchmark-action-counts}
  \begingroup\footnotesize
\setlength{\tabcolsep}{1.25pt}
\renewcommand{\arraystretch}{1.00}
\begin{tabular*}{\linewidth}{@{\extracolsep{\fill}}lcccccccccccc@{}}
\toprule
 & \multicolumn{2}{c}{\policyheading{Awaken-RUA}} & \multicolumn{2}{c}{\policyheading{Awaken-HI}} & \multicolumn{2}{c}{\policyheading{WB-WAM}} & \multicolumn{2}{c}{\policyheading{\(\pi_{0.5}\)}} & \multicolumn{2}{c}{\policyheading{\(\Psi_0\)}} & \multicolumn{2}{c}{\policyheading{GR00T N1.7}} \\
\cmidrule(lr){2-3}\cmidrule(lr){4-5}\cmidrule(lr){6-7}\cmidrule(lr){8-9}\cmidrule(lr){10-11}\cmidrule(lr){12-13}
\textbf{Action family} & ID & OOD & ID & OOD & ID & OOD & ID & OOD & ID & OOD & ID & OOD \\
\midrule
Place \& release & 206/241 & 111/152 & 137/151 & 58/92 & 87/121 & 34/71 & 81/111 & 36/78 & 38/82 & 15/58 & 33/62 & 6/45 \\
Hand setup \& grasp & 130/134 & 97/120 & 106/125 & 71/111 & 90/118 & 52/102 & 85/113 & 51/100 & 67/94 & 44/90 & 67/104 & 44/104 \\
Pick up \& lift & 206/216 & 149/200 & 123/180 & 77/155 & 95/152 & 41/132 & 92/166 & 54/150 & 61/155 & 33/143 & 42/161 & 25/147 \\
Push \& press & 79/80 & 63/72 & 50/70 & 45/69 & 46/61 & 40/50 & 43/68 & 40/51 & 29/47 & 24/43 & 42/58 & 30/52 \\
Open \& close & 119/120 & 105/115 & 95/117 & 89/110 & 82/116 & 72/108 & 90/111 & 79/102 & 57/106 & 55/97 & 62/104 & 53/90 \\
Approach \& align & 253/253 & 239/245 & 217/222 & 217/223 & 219/220 & 215/220 & 215/221 & 207/221 & 199/220 & 200/220 & 207/223 & 207/222 \\
Carry \& turn & 96/98 & 51/56 & 61/64 & 35/36 & 41/41 & 14/15 & 48/51 & 19/20 & 17/19 & 4/4 & 17/21 & 4/4 \\
Posture reset & 42/43 & 29/31 & 37/39 & 21/23 & 30/31 & 9/10 & 16/25 & 9/12 & 7/9 & 1/1 & 7/15 & 1/2 \\
\bottomrule
\end{tabular*}
\endgroup

\end{table}

\endgroup
\clearpage
\subsection{Execution Efficiency}
\label{app:completion-times}

We use the final simulation timestamp for each successful trial and
charge failures the task's full time limit \(B_i\) (Table~\ref{tab:task-times}).
For task \(i\), \(n_i\) of 20 trials succeed with mean time \(\bar t_i\).
We average over all 20 trials, then divide by the task's time limit.
If all trials fail, \(T_i=B_i\).
\begingroup
\setlength{\abovedisplayskip}{4pt}
\setlength{\belowdisplayskip}{4pt}
\begin{equation}
  T_i=\frac{n_i\bar t_i+(20-n_i)B_i}{20},\qquad
  \text{Norm. time}=\frac{1}{18}\sum_{i=1}^{18}T_i/B_i .
  \label{eq:normalized-time}
\end{equation}
\endgroup

\begin{table}[H]
  \centering\footnotesize
  \renewcommand{\arraystretch}{1.12}
  \caption{\textbf{Completion times (s).}
    Tasks follow the order in Table~\ref{tab:benchmark-per-task}.
    Entries show means over successful trials, with counts in parentheses.
    Dashes indicate no successes. Each split ends with means over successes and over all 360 trials.}
  \label{tab:task-times}
  \begingroup
\setlength{\tabcolsep}{1.5pt}
\newcommand{\tasktime}[2]{#1\makebox[2.6em][r]{\scriptsize(#2)}}
\newcommand{\nosuccess}{\textemdash\hspace{2.2em}}
\begin{tabular*}{\linewidth}{@{\extracolsep{\fill}}lrrrrrrr@{}}
\toprule
\textbf{(a) In-distribution (ID)} & \textbf{Limit (s)} & \policyheading{Awaken-RUA} & \policyheading{Awaken-HI} & \policyheading{WB-WAM} & \policyheading{$\pi_{0.5}$} & \policyheading{$\Psi_0$} & \policyheading{GR00T N1.7} \\
\midrule
Carry box & 10.80 & \tasktime{9.32}{20} & \tasktime{7.26}{20} & \tasktime{8.77}{19} & \tasktime{7.42}{18} & \tasktime{7.77}{15} & \nosuccess \\
Open bin & 10.42 & \tasktime{5.48}{20} & \tasktime{5.85}{16} & \tasktime{6.32}{17} & \tasktime{6.38}{19} & \tasktime{5.87}{7} & \tasktime{5.81}{14} \\
Push chair & 10.94 & \tasktime{6.85}{20} & \tasktime{6.87}{13} & \tasktime{7.57}{18} & \tasktime{7.70}{19} & \tasktime{8.15}{13} & \tasktime{7.24}{16} \\
Open oven & 8.80 & \tasktime{6.09}{20} & \tasktime{5.55}{18} & \tasktime{5.72}{20} & \tasktime{6.12}{12} & \tasktime{5.84}{17} & \tasktime{5.92}{11} \\
Close door & 11.46 & \tasktime{8.16}{19} & \tasktime{7.78}{17} & \tasktime{8.55}{13} & \tasktime{7.49}{18} & \tasktime{8.94}{9} & \tasktime{8.02}{11} \\
Open door & 13.14 & \tasktime{8.27}{20} & \tasktime{8.51}{10} & \tasktime{9.40}{15} & \tasktime{8.48}{9} & \tasktime{8.63}{2} & \tasktime{8.97}{6} \\
Press button & 8.28 & \tasktime{2.77}{19} & \tasktime{5.11}{10} & \tasktime{5.85}{2} & \tasktime{5.99}{3} & \tasktime{3.44}{1} & \tasktime{5.81}{6} \\
Pick up drill & 11.32 & \tasktime{9.24}{17} & \tasktime{7.84}{8} & \tasktime{8.86}{5} & \tasktime{7.78}{4} & \nosuccess & \tasktime{8.98}{6} \\
Lift box & 5.22 & \tasktime{4.45}{20} & \tasktime{2.53}{15} & \tasktime{3.68}{17} & \tasktime{2.79}{13} & \tasktime{3.32}{16} & \tasktime{5.08}{1} \\
Open fridge & 10.76 & \tasktime{8.70}{20} & \tasktime{7.54}{15} & \tasktime{8.29}{17} & \tasktime{7.80}{15} & \tasktime{8.28}{11} & \tasktime{7.59}{8} \\
Stow medicine & 13.96 & \tasktime{9.77}{4} & \tasktime{8.47}{15} & \tasktime{10.62}{16} & \tasktime{8.83}{9} & \tasktime{10.24}{6} & \nosuccess \\
\addlinespace[3pt]
Pack basket & 48.02 & \tasktime{40.15}{19} & \tasktime{24.01}{12} & \nosuccess & \tasktime{24.94}{2} & \nosuccess & \nosuccess \\
Pass drill & 31.20 & \tasktime{22.39}{13} & \tasktime{14.83}{13} & \tasktime{18.00}{14} & \tasktime{17.54}{13} & \tasktime{17.71}{5} & \tasktime{19.84}{1} \\
Load shelves & 117.26 & \tasktime{65.41}{14} & \tasktime{93.44}{1} & \nosuccess & \nosuccess & \nosuccess & \nosuccess \\
Place cup & 14.70 & \tasktime{11.96}{15} & \tasktime{10.46}{3} & \tasktime{12.21}{3} & \tasktime{11.63}{3} & \nosuccess & \nosuccess \\
Sort objects & 61.36 & \tasktime{34.86}{18} & \tasktime{43.58}{14} & \tasktime{48.31}{6} & \tasktime{47.40}{2} & \nosuccess & \tasktime{52.84}{5} \\
Retrieve basket & 63.96 & \tasktime{52.74}{8} & \tasktime{48.45}{10} & \nosuccess & \nosuccess & \nosuccess & \tasktime{41.31}{2} \\
Discard bottle & 65.88 & \tasktime{39.70}{20} & \tasktime{35.68}{8} & \tasktime{43.33}{8} & \tasktime{42.22}{5} & \tasktime{32.20}{1} & \tasktime{38.19}{2} \\
\midrule
\multicolumn{2}{@{}l}{\textbf{Successful trials only}} & \tasktime{\textbf{17.58}}{306} & \tasktime{\textbf{13.87}}{218} & \tasktime{\textbf{11.22}}{190} & \tasktime{\textbf{9.67}}{164} & \tasktime{\textbf{7.68}}{103} & \tasktime{\textbf{11.26}}{89} \\
\multicolumn{2}{@{}l}{\textbf{All trials, failures at limit}} & \textbf{21.08}\hspace{2.6em} & \textbf{23.81}\hspace{2.6em} & \textbf{26.21}\hspace{2.6em} & \textbf{26.34}\hspace{2.6em} & \textbf{27.69}\hspace{2.6em} & \textbf{27.56}\hspace{2.6em} \\
\addlinespace[7pt]
\midrule
\textbf{(b) Out-of-distribution (OOD)} & \textbf{Limit (s)} & \policyheading{Awaken-RUA} & \policyheading{Awaken-HI} & \policyheading{WB-WAM} & \policyheading{$\pi_{0.5}$} & \policyheading{$\Psi_0$} & \policyheading{GR00T N1.7} \\
\midrule
Carry box & 10.80 & \tasktime{9.59}{19} & \tasktime{7.63}{20} & \tasktime{8.88}{19} & \tasktime{7.82}{16} & \tasktime{8.48}{11} & \tasktime{8.86}{1} \\
Open bin & 10.42 & \tasktime{5.67}{20} & \tasktime{6.22}{18} & \tasktime{6.67}{15} & \tasktime{6.21}{19} & \tasktime{5.98}{8} & \tasktime{6.46}{11} \\
Push chair & 10.94 & \tasktime{7.03}{19} & \tasktime{7.36}{13} & \tasktime{8.24}{17} & \tasktime{7.73}{19} & \tasktime{9.02}{14} & \tasktime{8.07}{14} \\
Open oven & 8.80 & \tasktime{6.28}{20} & \tasktime{5.33}{13} & \tasktime{5.87}{19} & \tasktime{5.66}{15} & \tasktime{5.89}{17} & \tasktime{6.15}{10} \\
Close door & 11.46 & \tasktime{8.22}{11} & \tasktime{8.05}{15} & \tasktime{8.33}{9} & \tasktime{7.35}{10} & \tasktime{8.41}{8} & \tasktime{8.36}{7} \\
Open door & 13.14 & \tasktime{8.27}{15} & \tasktime{8.83}{13} & \tasktime{9.91}{13} & \tasktime{8.71}{9} & \tasktime{8.36}{3} & \tasktime{9.12}{5} \\
Press button & 8.28 & \tasktime{4.05}{11} & \tasktime{5.58}{5} & \tasktime{4.66}{1} & \tasktime{7.20}{2} & \tasktime{4.50}{1} & \tasktime{7.17}{3} \\
Pick up drill & 11.32 & \tasktime{9.25}{11} & \tasktime{7.71}{3} & \tasktime{10.04}{1} & \tasktime{8.39}{2} & \nosuccess & \tasktime{8.01}{3} \\
Lift box & 5.22 & \tasktime{4.42}{15} & \tasktime{3.00}{7} & \tasktime{4.17}{7} & \tasktime{3.66}{6} & \tasktime{4.01}{8} & \nosuccess \\
Open fridge & 10.76 & \tasktime{8.90}{19} & \tasktime{7.79}{14} & \tasktime{8.37}{16} & \tasktime{7.76}{10} & \tasktime{8.60}{6} & \tasktime{8.07}{8} \\
Stow medicine & 13.96 & \tasktime{9.60}{2} & \tasktime{9.11}{12} & \tasktime{9.56}{4} & \tasktime{9.01}{6} & \tasktime{8.78}{1} & \nosuccess \\
\addlinespace[3pt]
Pack basket & 48.02 & \tasktime{40.40}{3} & \nosuccess & \nosuccess & \nosuccess & \nosuccess & \nosuccess \\
Pass drill & 31.20 & \tasktime{20.66}{1} & \tasktime{15.87}{7} & \tasktime{16.65}{2} & \tasktime{19.84}{4} & \tasktime{19.05}{2} & \nosuccess \\
Load shelves & 117.26 & \tasktime{69.60}{10} & \tasktime{80.76}{1} & \nosuccess & \nosuccess & \nosuccess & \nosuccess \\
Place cup & 14.70 & \tasktime{14.42}{1} & \nosuccess & \tasktime{12.44}{1} & \nosuccess & \nosuccess & \nosuccess \\
Sort objects & 61.36 & \tasktime{35.66}{12} & \tasktime{43.56}{2} & \nosuccess & \nosuccess & \nosuccess & \tasktime{54.26}{1} \\
Retrieve basket & 63.96 & \tasktime{52.53}{9} & \tasktime{44.10}{4} & \nosuccess & \nosuccess & \tasktime{50.60}{1} & \tasktime{44.52}{1} \\
Discard bottle & 65.88 & \tasktime{40.36}{15} & \tasktime{40.79}{7} & \tasktime{46.86}{5} & \tasktime{34.04}{3} & \nosuccess & \nosuccess \\
\midrule
\multicolumn{2}{@{}l}{\textbf{Successful trials only}} & \tasktime{\textbf{16.57}}{213} & \tasktime{\textbf{11.01}}{154} & \tasktime{\textbf{9.46}}{129} & \tasktime{\textbf{8.21}}{121} & \tasktime{\textbf{8.07}}{80} & \tasktime{\textbf{8.86}}{64} \\
\multicolumn{2}{@{}l}{\textbf{All trials, failures at limit}} & \textbf{23.80}\hspace{2.6em} & \textbf{26.22}\hspace{2.6em} & \textbf{27.47}\hspace{2.6em} & \textbf{27.26}\hspace{2.6em} & \textbf{28.07}\hspace{2.6em} & \textbf{28.15}\hspace{2.6em} \\
\bottomrule
\end{tabular*}
\endgroup

\end{table}

\clearpage
\section{Real-to-Sim Calibration and Validation}
\label{app:visual-configurations}

\subsection{Calibration Settings}
\label{app:calibration-settings}

\begin{table}[H]
  \centering
  \small
  \setlength{\tabcolsep}{4pt}
  \renewcommand{\arraystretch}{1.18}
  \caption{\textbf{Calibration settings.}
    Platform settings are shared. Other parameters depend on the
    deployment, robot, scene or evaluation.}
  \label{tab:app-scope-stoploss}
  \begin{tabularx}{\textwidth}{@{}l >{\raggedright\arraybackslash}p{5.7cm} >{\raggedright\arraybackslash}X@{}}
    \rSimTop
    \textbf{Scope} & \textbf{Parameters} & \textbf{Evidence or selection rule} \\
    \midrule
    Platform & Robot geometry, native materials, actuator model, control and rendering code &
    Use free motion and loaded grasp tests for the hand. Check appearance changes across tasks. \\
    Deployment & WBT weights, action decoding, 30 to 50\,Hz resampling, action prefix, wrist mode and hand timing &
    Match the deployment code and prefetch timing. Early recordings use zero wrist targets. The sorting policy uses active wrists. \\
    Robot & Factory stereo intrinsics, baseline, head-camera mounting transform and time offset &
    Fit the mount and time offset to limb silhouettes. Freeze the mount before stereo object registration. \\
    Scene & Floor plane, support heights, object masses, collision geometry and initial poses &
    Use LiDAR, direct weighing and stereo registration. Model hollow containers with thin shells. \\
    Evaluation & Reference root pose, hand commands, stage instructions, scoring criteria and matched seeds &
    Check state fields and stage criteria against deployment and evaluation logs. Match seeds within each ablation. \\
    \rSimBottom
  \end{tabularx}
\end{table}

\paragraph{Scene and camera registration.}
For tabletop sorting, we register the static scene from LiDAR scans.
The 95th percentile of the floor residual is 5.05\,mm.
For a moving camera, stereo ORB-SLAM3~\cite{campos2021orbslam3} can estimate
the camera pose \(T^W_C(t)\) from static features. With the camera mount
and measured joints giving \(T^B_C(q_t)\), the base pose is
\begin{equation}
  T^W_B(t) = T^W_C(t)\bigl(T^B_C(q_t)\bigr)^{-1}.
  \label{eq:camera-to-base}
\end{equation}

\paragraph{Objects and lighting.}
We segment objects with SAM~2.1 and estimate their poses with FoundationStereo
and FoundationPose, using DINOv2 features to resolve symmetries.
Measured meshes replace distorted surfaces. An inverse-ACES shader prevents
double tone mapping of the 3DGS background. Bright regions of the reconstruction
guide estimates of light positions and color temperatures.

\paragraph{Actuator timing.}
We estimate the body actuator delay by minimizing the difference between
measured torque and the torque predicted by the PD controller from logged
500\,Hz commands and joint states. The best fit for all 25 body joints was
8\,ms, or four physics steps. Lower-body friction follows actuator specifications.
The 13 upper-body joints use three friction levels based on rated torque.

\paragraph{Wrists, hands and contact.}
In tabletop sorting, each wrist uses a four-slider closed chain with spherical
joints, a 10\,ms delay and a first-order lag of 7.3--10.6\,ms.
Implicit finger actuators use the native gains and a distal torque limit
of 0.50\,N\(\cdot\)m. We match the deployed quintic opening and closing
schedule, 0.05\,rad opening soft limit and 0.9\,s command lockout.
We use the TGS solver with 8/4 iterations. Foot friction matches the measured
floor friction. Hand contacts use higher friction, increased finger damping
and a 0.50\,mm contact offset.

\clearpage
\subsection{Replay and Physical Validation}
\label{app:replay-details}

We use replay to separate errors in action prediction from errors in execution.
These tests do not contribute trials to the zero-shot comparison
(Appendix~\ref{app:zero-shot}).

\paragraph{Observation replay.}
With physics disabled, we compare predictions from recorded and rendered
images on 15 grasp frames using five samples per frame and condition.
Compared with the linear ACES baseline, a fitted image processor reduced
pixel MAE from 22.78 to 17.88 intensity levels, yet increased left-wrist
trajectory RMSE in the robot's base frame from 11.32 to 17.01\,mm
(Figure~\ref{fig:real2sim-pipeline}a).
Applying ACES to the linear HDR buffer (11.38\,mm), adding radial
vignetting (11.86\,mm), or restricting the fitted processor to the robot
arm (12.36\,mm) or outer scene (13.94\,mm) also increased wrist RMSE.
We therefore retain the linear ACES renderer without additional image
correction.

\paragraph{Command replay.}
With recorded feedback, the whole-body tracker reproduced logged motor targets with
\(0.001^\circ\) RMSE across 41,635 frames from 13 recordings.
With simulated feedback, we compared reference timing over 12 contact-free
windows from seven recordings, four each for walking, standing reaches and
walking reaches (Table~\ref{tab:command-resampling}).

\begin{table}[H]
  \centering\small
  \caption{\textbf{Tracking error with simulated feedback.}
    Both conditions use the deployed weights and a 0.2\,s blending interval. Entries report RMSE.}
  \label{tab:command-resampling}
  \begin{tabular*}{\linewidth}{@{\extracolsep{\fill}}lrrrr@{}}
    \rSimTop
    Reference timing & 25 motors (\(^\circ\)) & Upper body (\(^\circ\)) & Wrists (mm) & Torso tilt (\(^\circ\)) \\
    \midrule
    Original 30\,Hz & 6.76 & 5.27 & 59.2 & 2.60 \\
    Resampled to 50\,Hz & 1.73 & 1.00 & 12.9 & 1.34 \\
    \rSimBottom
  \end{tabular*}
\end{table}

\paragraph{Tracking and contact.}
Friction and delay calibration improved upper-body tracking more than leg
tracking. Foot strikes accounted for 93\% of the remaining body MSE
(Figure~\ref{fig:real2sim-pipeline}b).
On a fixed-base bench, we masked intervals of object contact. Finger tracking
improved in all 44 held-out events, and the error in time to the closing
threshold fell from 187.9 to 6.7\,ms (panel c). Under load, calibration reduced slip
for both the 60\,g mug and the 25\,g toy car (panel d).

\begin{figure}[H]
  \centering
  \includegraphics[width=\textwidth]{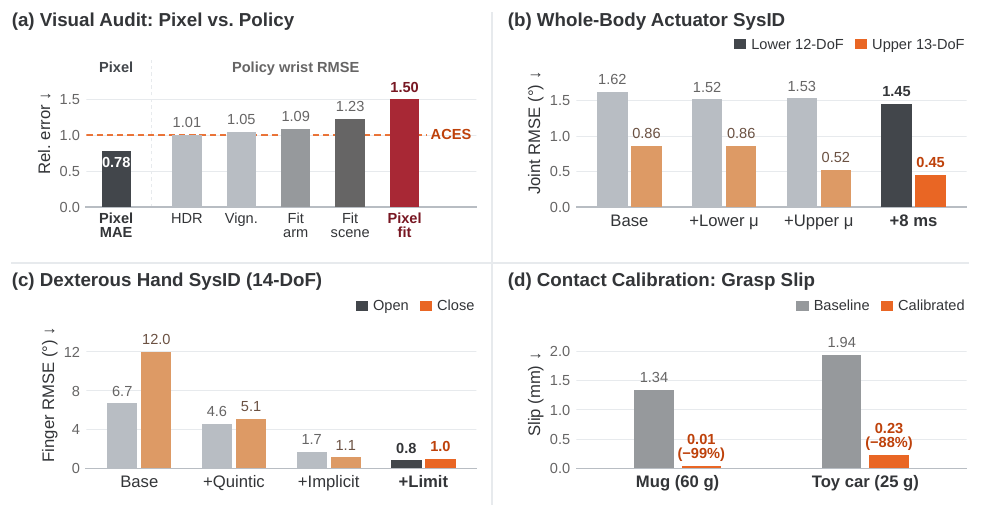}
  \caption{\rev{\textbf{Replay and contact tests.}
    (a) Pixel MAE and left-wrist prediction RMSE relative to linear ACES
    across full-frame and regional image adjustments.
    (b) Tracking errors for 12 lower-body and 13 upper-body joints on held-out trajectories.
    (c) Finger tracking errors over 44 held-out opening and closing events.
    (d) Object slip during a \(0.32\,g\) shake test.}}
  \label{fig:real2sim-pipeline}
\end{figure}

\clearpage
\subsection{Closed-Loop Ablations}
\label{app:sorting-ablations}
\label{sec:visual-ablations}

We ran 38 comparisons on an earlier version of object sorting,
using the same 78 starting states throughout.
The reference configuration used \(1280{\times}1088\) pinhole rendering
and asynchronous real-time chunking.
Tables~\ref{tab:app-ablation36} and~\ref{tab:app-rendering} report unadjusted
\(p\)-values from two-sided exact McNemar tests.

\textbf{Camera mounting pose.}
With the original camera pose, simulated successes rose from 62 to 70
out of 78, closer to the 69 observed on the real robot. Yet the mug's
vertical projection error rose from 1.2 to 17.4 pixels. Matching success
rates alone can therefore mask camera calibration errors.

\begin{table}[H]
  \centering
  \footnotesize
  \setlength{\tabcolsep}{2.5pt}
  \renewcommand{\arraystretch}{1.04}
  \caption{\textbf{Tabletop sorting with a common reference.}
    Change is the difference in successes from the calibrated baseline
    (62 of 78 trials).}
  \label{tab:app-ablation36}
  \begin{tabular*}{\linewidth}{@{\extracolsep{\fill}}llrrr@{}}
  \rSimTop
  \textbf{Calibrated setting} & \textbf{Alternative tested} & \textbf{Successes} & \textbf{Change} & \(\boldsymbol{p}\) \\
\midrule
\multicolumn{5}{@{}l}{\textcolor{engineaigray}{\textbf{Scene geometry}}} \\
Measured mass and hollow basket collisions & Original masses and collision geometry & 55 & \(-7\) & 0.230 \\
Floor height from LiDAR & Original floor height & 62 & 0 & 1.000 \\
Basket scale from stereo & Original basket scale & 65 & \(+3\) & 0.664 \\
\midrule
\multicolumn{5}{@{}l}{\textcolor{engineaigray}{\textbf{Camera}}} \\
Wide field of view & Narrow field of view & 0 & \(-62\) & \(<0.001\) \\
Factory camera intrinsics & Generic camera intrinsics & 63 & \(+1\) & 1.000 \\
Calibrated camera mount & Uncorrected camera mount & 70 & \(+8\) & 0.096 \\
\midrule
\multicolumn{5}{@{}l}{\textcolor{engineaigray}{\textbf{Policy inputs and command timing}}} \\
Commanded hand state & Measured hand state & 60 & \(-2\) & 0.832 \\
Reference base pose & Measured base pose & 62 & 0 & 1.000 \\
Share five actions between predictions & No shared action prefix & 4 & \(-58\) & \(<0.001\) \\
Shared prefix, asynchronous inference & No prefix, synchronous inference with zero delay & 4 & \(-58\) & \(<0.001\) \\
Action smoothing and clamping & No smoothing or clamping & 48 & \(-14\) & 0.020 \\
Resample actions from 30 to 50 Hz & Play 30 Hz actions at 50 Hz & 61 & \(-1\) & 1.000 \\
40 ms hand command debounce & No debounce & 62 & 0 & 1.000 \\
Limit action rate before smoothing & No rate limit before smoothing & 62 & 0 & 1.000 \\
\midrule
\multicolumn{5}{@{}l}{\textcolor{engineaigray}{\textbf{Whole-body tracking, hands and contact}}} \\
Deployed WBT weights & Earlier WBT weights & 11 & \(-51\) & \(<0.001\) \\
Active wrists & Locked wrists & 17 & \(-45\) & \(<0.001\) \\
Fitted actuator delay and friction & No actuator delay or friction & 57 & \(-5\) & 0.424 \\
Smooth finger motion with a 0.9 s lockout & Original finger trajectories and timing & 60 & \(-2\) & 0.832 \\
Fitted hand torque limits & Original hand torque limits & 64 & \(+2\) & 0.804 \\
Implicit finger actuators & Original finger actuators & 64 & \(+2\) & 0.839 \\
Corrected finger collision filtering & Original finger collision filtering & 66 & \(+4\) & 0.454 \\
Fitted friction and contact offsets & Original hand and foot contact parameters & 67 & \(+5\) & 0.383 \\
\midrule
\multicolumn{5}{@{}l}{\textcolor{engineaigray}{\textbf{Timing variants}}} \\
Five-frame prefetch delay & One-frame delay & 56 & \(-6\) & 0.345 \\
Five-frame prefetch delay & Ten-frame delay & 65 & \(+3\) & 0.690 \\
Execute 25 frames per chunk & Execute 50 frames per chunk & 63 & \(+1\) & 1.000 \\
\midrule
\multicolumn{5}{@{}l}{\textcolor{engineaigray}{\textbf{Multiple settings changed together}}} \\
Calibrated background and foreground & Original background, lighting and foreground & 18 & \(-44\) & \(<0.001\) \\
Calibrated physics and control & Original collisions, control and contact & 1 & \(-61\) & \(<0.001\) \\
  \rSimBottom
\end{tabular*}

\end{table}

\begin{table}[H]
  \centering
  \footnotesize
  \setlength{\tabcolsep}{2.5pt}
  \renewcommand{\arraystretch}{1.04}
  \caption{\textbf{Rendering calibration for object sorting.}
    Each row compares successive settings on the same 78 starts.
    Five further tests varied color and exposure.}
  \label{tab:app-rendering}
  \begin{tabular*}{\linewidth}{@{\extracolsep{\fill}}llrrrr@{}}
  \rSimTop
  \textbf{Starting configuration} & \textbf{Rendering change} & \textbf{Before} & \textbf{After} & \textbf{Change} & \(\boldsymbol{p}\) \\
  \midrule
Raw 3DGS background & Clean basket regions, invert ACES and add lights & 18 & 38 & \(+20\) & 0.002 \\
Cleaned basket regions and adjusted lighting & Add solid table meshes & 38 & 63 & \(+25\) & \(<0.001\) \\
Solid tabletop and matte hands & Update mug, toy car and basket materials & 63 & 65 & \(+2\) & 0.832 \\
Matte hands, no floor overlay & Update robot body materials & 65 & 69 & \(+4\) & 0.424 \\
Updated body, matte hands, no floor overlay & Replace matte hands with metallic hands & 69 & 61 & \(-8\) & 0.115 \\
Updated body, metallic hands, no floor overlay & Add a neutral gray floor & 61 & 62 & \(+1\) & 1.000 \\
  \rSimBottom
\end{tabular*}

  \par\smallskip\raggedright
  We retained the metallic finish to match the physical robot even though
  fewer sorting trials succeeded with it than with matte hands.
\end{table}

\clearpage
\subsection{Cross-Task Ablations}
\label{app:stage-sensitivity}
\label{sec:factory2-results}
\label{sec:factory2-pairs}

We tested each calibration change on ten matched seeds at 50\,Hz
(Table~\ref{tab:real2sim-stages}). For medicine storage, we scored both
stages in the same trials with a 36\,s limit. The object pose variant
shifted the box by 5\,cm along \(y\). For sorting and shelf loading, we
tested each stage range separately. In sorting, the color variant changed
the 3DGS background color and RGB gains.

\textbf{Shelf loading protocol.}
The 150 trials used a 3,000-step limit, \(672{\times}672\) images and
synchronous 50-frame action chunks. S3 and S6 began with a recorded grasp.
This earlier protocol checked hand proximity at pickup and heading at
placement. The benchmark checks hand contact at pickup and heading on
return to the cart (Appendix~\ref{app:stage-criteria}).

\begin{table}[H]
  \centering
  \renewcommand{\arraystretch}{1.15}
  \small
  \caption{\rev{\textbf{Cross-task stage success after reverting one calibration setting.}
    Counts are out of ten trials per setting. The object pose change does not
    apply to S6--S7 because the robot starts with the white part in hand.}}
  \label{tab:real2sim-stages}
  \setlength{\tabcolsep}{4pt}
  \begin{tabular*}{\linewidth}{@{\extracolsep{\fill}}llrrrr@{}}
    \rSimTop
    \textbf{Task} & \textbf{Stage or stage range} & \textbf{Calibrated} & \multicolumn{3}{c}{\textbf{Setting reverted}} \\
    \cmidrule(l){4-6}
    & & & Camera mount & Color / rendering & Object pose \\
    \midrule
    Stow medicine & Approach & 10 & 10 & 9 & 10 \\
                      & Stable placement & 8 & 8 & 8 & 6 \\
    \midrule
    Load shelves & S1--S2\enspace Approach and lift black part & 7 & 1 & 5 & 7 \\
                    & S3--S4\enspace Place black part and face cart & 7 & 9 & 10 & 6 \\
                    & S5\enspace Lift white part & 10 & 9 & 7 & 3 \\
                    & S6--S7\enspace Place white part and face cart & 10 & 10 & 9 & --- \\
    \midrule
    Sort objects & S1--S3\enspace Pick up mug and toy car & 7 & 4 & 2 & 4 \\
                    & S4--S6\enspace Turn and place both objects & 6 & 3 & 4 & 4 \\
    \rSimBottom
  \end{tabular*}
\end{table}

\textbf{Shelf loading by stage.}
With the original camera mount, successes fell from seven to one during
approach and pickup (S1--S2) and rose from seven to nine during placement
and return (S3--S4). All 11 confidence intervals include zero
(Figure~\ref{fig:factory2-intervals}), so the direction of these effects
remains uncertain.

\textbf{Paired comparisons.}\label{app:r4-intervals}
We paired trials by seed within each stage range and batch. We used
Bonferroni-adjusted Clopper--Pearson bounds for the proportions of pairs
in which only one setting succeeded. For S1--S2, we averaged the bounds
from two batches of five pairs each.

\begin{figure}[H]
  \centering
  \includegraphics[width=\textwidth]{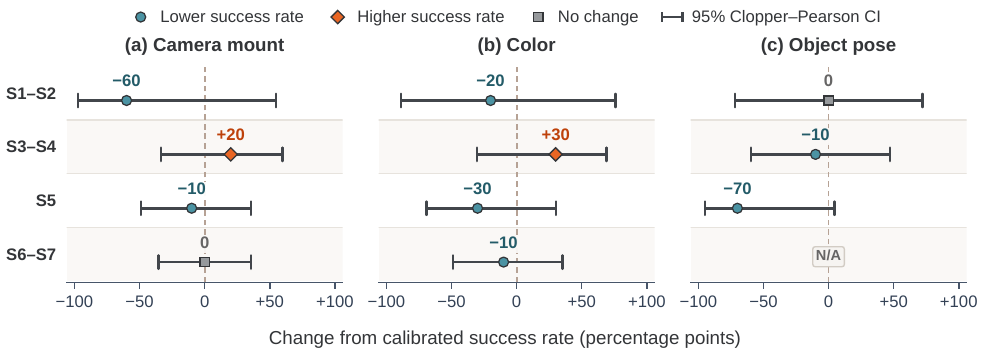}
  \caption{\textbf{Shelf loading sensitivity.}
    Points show the success rate after reverting a setting minus the calibrated
    rate. Lines show conservative 95\% confidence intervals.}
  \label{fig:factory2-intervals}
\end{figure}

\clearpage
\subsection{Zero-Shot Real-to-Sim Evaluation}
\label{app:zero-shot}

We evaluated each policy on three complete tasks and four stage ranges
of shelf loading (Table~\ref{tab:paired-rates}). For each of these seven
groups, we ran ten trials on the robot and ten in simulation, for a total
of 280 trials across both policies. Initial conditions could vary between
the two environments, so we compared group success rates.

\begin{table}[H]
  \centering\footnotesize
  \renewcommand{\arraystretch}{1.30}
  \caption{\textbf{Zero-shot success rates across seven evaluation groups.}
    Each rate is based on ten trials. Means give each group equal weight.
    The last two columns compare real and simulated rates.}
  \label{tab:paired-rates}
  \begingroup
\setlength{\tabcolsep}{2pt}
\begin{tabular*}{\linewidth}{@{\extracolsep{\fill}}ll*{7}{c}rcc@{}}
\toprule
\multirow{3}{*}{\textbf{Policy}} & \multirow{3}{*}{\shortstack[l]{\textbf{Success}\\\textbf{rate} (\%)}} &  & \multicolumn{4}{c}{\textbf{Load shelves}} &  & & \multirow{3}{*}{\shortstack{\textbf{Mean}\\(\%)}} & \multirow{3}{*}{\shortstack{\textbf{Pearson}\\\textbf{correlation}\,\(\uparrow\)}} & \multirow{3}{*}{\textbf{MMRV}\,\(\downarrow\)} \\
\cmidrule(lr){4-7}
 & & \footnotesize\shortstack{Stow\\medicine} & \footnotesize\shortstack{Lift\\black} & \footnotesize\shortstack{Place\\black} & \footnotesize\shortstack{Lift\\white} & \footnotesize\shortstack{Place\\white} & \footnotesize\shortstack{Sort\\objects} & \footnotesize\shortstack{Retrieve\\basket} & & & \\
 & & \footnotesize S1--S3 & \footnotesize S1--S2 & \footnotesize S3--S4 & \footnotesize S5 & \footnotesize S6--S7 & \footnotesize S1--S6 & \footnotesize S1--S5 & & & \\
\midrule
\multirow{2}{*}{Awaken-HI} & Real & 90 & 100 & 100 & 90 & 100 & 90 & 90 & 94.29 & \multirow{2}{*}{0.609} & \multirow{2}{*}{0.029} \\
 & Sim & 90 & 100 & 80 & 80 & 100 & 80 & 80 & 87.14 &  &  \\
\addlinespace[3pt]
\multirow{2}{*}{GR00T N1.7} & Real & 70 & 20 & 70 & 60 & 80 & 60 & 20 & 54.29 & \multirow{2}{*}{0.721} & \multirow{2}{*}{0.129} \\
 & Sim & 60 & 10 & 40 & 10 & 60 & 10 & 10 & 28.57 &  &  \\
\midrule
\multicolumn{10}{@{}l}{\textbf{Pooled (14 pairs)}} & \textbf{0.893} & \textbf{0.079} \\
\bottomrule
\end{tabular*}
\endgroup

\end{table}

\paragraph{From stage ranges to task scores.}
For each policy and environment, we average the four shelf-loading rates.
For example, the simulated rates for \mbox{GR00T N1.7} are
10\%, 40\%, 10\% and 60\%, giving a mean of 30\%. Its real mean is 57.5\%.
For \ourPolicy, the corresponding simulated and real means are 90\% and
97.5\%. These means describe performance across the four starting points.
They do not estimate the probability of completing all seven stages in one trial.

\paragraph{Sensitivity to weighting.}
Figure~\ref{fig:real2sim-agreement} gives each task equal weight, so shelf
loading contributes two of eight policy--task pairs. Giving each group
equal weight instead raises its contribution to eight of fourteen pairs.
Pearson correlation falls from \(0.902\) to \(0.893\), and MMRV rises
from \(0.0625\) to \(0.079\).

\paragraph{Mean maximum rank violation.}
For entry \(i\), let \(r_i\) and \(s_i\) denote the real and simulated
scores on a 0--1 scale. We compare each
entry with all others, including entries from different tasks~\cite{li2025simpler}.
Let \(D_i\) contain the indices \(j\) for which the strict comparisons
\(r_i>r_j\) and \(s_i>s_j\) give different answers. For \(N\) entries,
\begin{equation}
  \mathrm{MMRV} = \frac{1}{N}\sum_{i=1}^{N}
    \max\!\left(\{0\}\cup\{\,|r_i-r_j| : j\in D_i\,\}\right).
  \label{eq:app-mmrv}
\end{equation}
An entry contributes zero if its ordering agrees with every other entry.
This metric can be positive even when both environments rank the two
policies in the same order within every task.

\clearpage
\endgroup
\end{document}